\documentclass[11pt]{article}

\usepackage[margin=1in]{geometry}
\usepackage[T1]{fontenc}
\usepackage{lmodern}

\usepackage{amsmath}
\usepackage{amssymb}      
\usepackage{amsthm}
\usepackage{mathtools}
\usepackage{bm}
\usepackage{graphicx}
\usepackage{enumitem}
\usepackage{url}
\usepackage{xcolor}
\usepackage{multirow}
\usepackage{booktabs}
\usepackage{tabularx}
\usepackage{subcaption}
\usepackage{float}
\usepackage[numbers,sort&compress]{natbib}  
\usepackage[colorlinks=true,linkcolor=blue,citecolor=blue,urlcolor=blue]{hyperref}
\usepackage{algorithm}        
\usepackage{algpseudocode}
\usepackage{orcidlink}
\usepackage{doi}

\renewcommand{\vec}[1]{\mathbf{#1}}

\algrenewcommand\algorithmicrequire{\textbf{Input:}}
\algrenewcommand\algorithmicensure{\textbf{Output:}}

\newtheorem{theorem}{Theorem}

\theoremstyle{remark}
\newtheorem{remark}[theorem]{Remark}

\newcommand{\R}{\mathbb{R}_{+}}
\newcommand{\E}{\mathbb{E}}
\renewcommand{\P}{\mathbb{P}}
\newcommand{\norm}[1]{{\left\| #1\right\|}}

\DeclareMathOperator{\Var}{Var}
\DeclareMathOperator{\Cov}{Cov}
\DeclareMathOperator*{\argmin}{argmin}

\newcommand{\keywords}[1]{\par\medskip\noindent\textbf{Keywords:} #1}

\title{Explanation Multiplicity}

\author{
  Vincent Guan\thanks{The first five authors contributed equally to this research and are listed alphabetically.}\,\orcidlink{0009-0005-5218-9233}\\
  University of British Columbia
  \and
  Jingyi Liu\footnotemark[1]\,\orcidlink{0009-0007-5252-6740}\\
  University of California, Los Angeles
  \and
  Fatoumata Sanogo\footnotemark[1]\,\orcidlink{0000-0001-8509-2124}\\
  Bates College
  \and
  Alexander Sietsema\footnotemark[1]\ \thanks{Corresponding author: \href{mailto:alexsietsema@math.ucla.edu}{alexsietsema@math.ucla.edu}}\,\orcidlink{0000-0003-2307-2747}\\
  University of California, Los Angeles
  \and
  Laura Weidensager\footnotemark[1]\,\orcidlink{0000-0001-7988-1485}\\
  Simon Fraser University
  \and
  Deanna Needell\,\orcidlink{0000-0002-8058-8638}\\
  University of California, Los Angeles
}
\date{}

\begin{document}
\maketitle

\begin{abstract}
  Post-hoc explanation metrics are a common strategy for explaining the outputs of black-box models. While many works have studied the robustness of model predictions to input perturbations through the lens of predictive multiplicity, the robustness of the \emph{explanations behind model predictions} to the observed label noise inherent in the problem has received considerably less attention. In this work, we develop a framework for explanation multiplicity based on the range of possible explanations for the classification of an individual across models, trained on labels drawn from an approximation of the underlying data distribution. We consider SHAP and gradient-based approaches to evaluate the feature importance under each trained model, and we derive asymptotic bounds for the explanation multiplicity across models. In particular, this analysis highlights theoretical limitations when applied to linear classification models. We then validate our theory on synthetic experiments and demonstrate the unique properties of explanation multiplicity compared to existing metrics for predictive multiplicity, and conclude with real-world experiments, where we observe that different protected groups achieve different levels of explanation multiplicity.
\end{abstract}


\section{Introduction}
\label{sec:introduction}

Machine learning models are increasingly being used in high-impact medical, financial, and social applications. Explaining the behavior of these models is therefore critical. Unfortunately, many common model architectures behave as black boxes, and admit very little intuitive understanding to their underlying decision making, which can cause serious problems in practice. For example, an internal Amazon AI hiring tool was found to be, unknown to its designers, consistently discriminating against female candidates due to dataset bias \cite{kodiyan2019overview}. Without tools to audit the decision-making process of models in practice, situations such as these are difficult to prevent.

Since pre-trained models may not admit intrinsic interpretations themselves, researchers have developed a variety of \textit{post-hoc explanation techniques}, in order to gain insights into a model's outputs \cite{zhou2021evaluating}. In this work, we focus on explanations for the outputs produced by classification models, when given a specific individual. Individual-level explanation metrics have been studied across a wide range of applications, including medical health records \cite{caterson2024application}, recidivism prediction \cite{wang2022effects}, fraud detection \cite{zhou2023user}, and general industrial applications \cite{le2023exploring}. A natural approach is to a measure the \textit{feature importance} value of each variable towards an individual's prediction \cite{han2022explanation,guidotti2018survey}. In this work, we consider two of the most popular feature importance methods in the literature: Shapley Additive Explanations (SHAP) \cite{lundberg2017unified} and gradient-based feature importance, which we describe in Section \ref{sec:background}.

For all explanation metrics, robustness is a key concern. Robustness is studied relative to many forms of variability, including input perturbations, model perturbations, and hyperparameter selection \cite{mishra2021survey}. We focus on model selection: analogously to the literature on predictive multiplicity \cite{marx2020predictive, george2025observational}, which seeks to quantify the robustness of model predictions for an individual across similarly performing models, we seek to quantify the robustness of model explanations for an individual's classification at a per-feature level across comparable models.

To formalize the notion of comparable models, it is natural to consider the \textit{Rashomon set} of models with nearly the same performance (see \eqref{eq:rashomon_set_general} and \cite{breiman2001statistical, fisher2019all}). Since many competing models may have fundamentally different explanations, training processes which select a single model may fail to capture the underlying problem structure. The Rashomon set of a problem provides a lens through which to study model selection, and has been used to study the reliability of model predictions metrics in previous work \cite{fisher2019all, muller2023empirical, laberge2023partial, rawal2026evaluating}.
\begin{figure}[tb]
    \centering
    \includegraphics[width=0.75\linewidth]{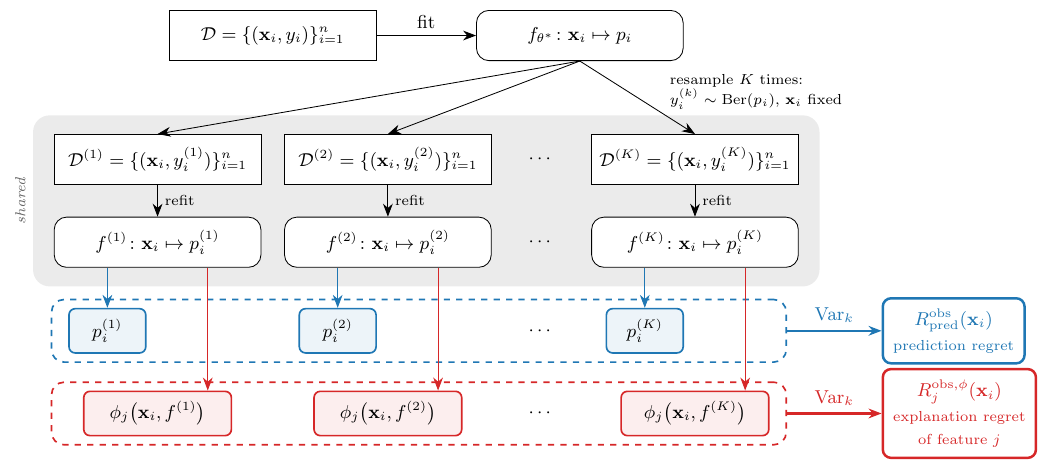}
    \caption{In contrast to the prediction regret framework in \cite{george2025observational}, which computes the variance of the predictions of re-fitted models from resampled labels, we compute the variance of the feature attributions of re-fitted models, in order to capture explanation regret.}
    \label{fig:methodology_figure}
\end{figure}%
However, the Rashomon set is difficult to compute in practice. Previous work \cite{george2025observational} introduces \textit{observational multiplicity} as an alternative approach to quantify robustness across comparable models. Noting that interpreting a single model trained on the data risks overfitting explanations to that specific label set,  \citet{george2025observational} considers a set of re-trained models across different realizations of the label set relative to the underlying distribution, and uses the term \textit{regret} to refer to unavoidable error incurred due to this randomness. \citet{george2025observational} also provide an empirical methodology for quantifying the observational regret, by approximating the label distribution using a trained model, and re-sampling the labels for subsequent trained models. In this work, we consider the effects of observational multiplicity on explanation metrics rather than on model predictions, which we term \textit{explanation multiplicity} and \textit{explanation regret}. We clarify the distinctions between the two frameworks in Figure~\ref{fig:methodology_figure}. As a first study better understand the underlying behaviors driving explanation multiplicity, we focus on simple model architectures which allow for theoretical study.

This paper is organized as follows: in Section~2, we provide background and definitions for the SHAP and gradient-based feature importance metrics, and quantify explanation multiplicity through the lens of explanation regret, observed across comparable models. In Section~3, we provide a theoretical analysis of the explanation regret and prove that this leads to limitations for linear models. We also derive an approximation of the explanation regret under logistic regression models with non-linear features, when paired with gradient-based importance. We validate our theory in Section~4.1 with experiments on synthetic data and provide further real data experiments in Section~4.2. Our goal with this work is to provide first insights into the manner in which label noise can affect explanation metric robustness.

\section{Multiplicity and Explanation}
\label{sec:background}
We consider a probabilistic classification task where we are given a dataset of $n$ labeled examples $\mathcal D= \{(\vec x_i,y_i)\}_{i=1}^n$. Each example consists of a feature vector $\vec{x}_i=(x_{i1}, \ldots x_{ij}, \ldots, x_{id})$. 
Our first step is to learn a probabilistic classifier $f \colon  \mathcal X \rightarrow [0,1]$, which takes as input a feature vector
$\vec x_i$ and returns as output the predicted probability $f(\vec x_i)$. We assume that each
classifier is specified by a vector of parameters $\bm \theta \in \Theta$, and write $f_{\bm \theta}$, when the parameterization is
relevant. We can access the model's classification probability $p_i$ for individual $\vec{x}_i=(x_{i1}, \ldots x_{ij}, \ldots, x_{id})$ via $p_i = f_{\bm \theta}(\vec{x}_i)$. We assume that the true probabilities $p_i^*$ are described by the true function $p_i^* = f_{\bm \theta^*}(\vec x_i) \coloneqq \P(y_i = 1 |\vec x_i)$. We fit the parameters $\bm \theta$ of our model using some procedure that depends on the dataset $\mathcal D$, for example using a loss function $\ell \colon [0,1] \times \{0,1\} \rightarrow  \R$ to finding 
\begin{equation}\label{eq:MLE}
\hat{\bm \theta }= \argmin_{\bm \theta \in \Theta} \sum_{i=1}^n\ell (f_{\bm \theta}(\vec x_i), y_i).
\end{equation}
\subsection{Feature Importance Metrics}
    For explainability, we choose a function $\phi\colon  \mathcal{X}\times \mathcal{F}\rightarrow \mathbb{R}^d$ that maps an individual $\vec x_i$ and a model $f$ to a $d$-dimensional vector whose $j$-th
    component $\phi_j(\vec x_i, f)$ quantifies the importance of feature~$j$ for the
    individual~$i$ under model~$f$.
     In particular, we consider Shapley Additive Explanation (SHAP) values and gradients as importance metrics, which we introduce in the following.
\subsubsection{SHAP values}
        The feature importance metric is the SHAP value:
\begin{equation}\label{eq:phi-SHAP}
    \phi_j^{\textup{SHAP}}(\vec  x_i, f) \coloneqq \textup{SHAP}_j(\vec x_i; f).
\end{equation}
The SHAP values are defined by the following. For a coalition $\vec u \subseteq [d] := \{1,\dots,d\}$
define the value function
\[
    v_{\vec x}(\vec u) := \mathbb{E}\big[ f(\vec X) \,\big|\, \vec X_{\vec u} = \vec x_{\vec u} \big],
\]
where $\vec x_{\vec u}$ denotes the restriction of $\vec x$ to the coordinates in $\vec u$, and
$v_{\vec x}(\emptyset) = \mathbb{E}[f(\vec X)]$. The \emph{SHAP value} of feature $j$ at $\vec x$ is
the Shapley value of the cooperative game $([d], v_{\vec x})$,
\begin{equation}\label{eq:shap}
   \textup{SHAP}_j(\vec x; f) := \sum_{\vec u \subseteq [d]\setminus\{j\}}
    \frac{|\vec u|!\,(d-|\vec u|-1)!}{d!}\,
    \big( v_{\vec x}(\vec u\cup\{j\}) - v_{\vec x}(\vec u) \big).
\end{equation}

SHAP values, based on classical game theory \cite{shapley1953value}, provide an additive explanation, and seek to divide the magnitude of an individual's deviation from the population mean among the features, providing a measure of relative importance of each feature. SHAP values are widely used across a number of applications \cite{antonini2024machine, ponce2024practical, wang2022towards}, and are particularly popular in finance \cite{lin2022model, lee2025impact, mokhtari2019interpreting, hjelkrem2023explaining}.

SHAP has been extended with model-specific estimators, most influentially the fast exact TreeSHAP algorithm for tree ensembles \cite{lundberg2020local}, which helped make SHAP-based explanation the default in applied work. However, SHAP can be computationally intractable for all but the simplest models. Hence, SHAP implementations often rely on sampling-based approximations which introduce randomness into the explanation process \cite{hwang2026explanation}. Different variants of SHAP have been proposed for this reason. The most popular ones are KernelSHAP \cite{lundberg2017unified} which approximates attributions by sampling coalitions and simulating feature "absence" by drawing replacement values from a background dataset, and recently LeverageSHAP \cite{musco2024provably}. LeverageSHAP proposes leverage-score sampling for provably more accurate SHAP estimation within a fixed background set.
\subsubsection{Gradients.}
The feature importance metric is the gradient of the predicted probability with respect to the features,
\begin{equation}\label{eq:phi-grad}
    \phi_j^{\nabla}(\vec x_i, f) \coloneqq \big(\nabla_{\vec x} f\bigr|_{\vec x_i}\big)_j.
\end{equation}
This is a natural measure of feature importance: how much would a small perturbation in individual i’s value of feature j shift their predicted probability?

The magnitudes of the entries of the gradient vector inform which features have the largest or smallest effects on the prediction value.
Simple gradient methods \cite{baehrens2010explain, simonyan2013deep} have been extended through approaches that scale gradients by input values, integrate gradients along paths from a baseline to the input, modify backward propagation rules, or aggregate gradients over perturbed inputs \cite{ancona2017towards,wang2024gradient}. Gradient-based explanation methods have been applied in settings including image processing, text classification, and molecular property prediction by helping identify most important input features and diagnose model behavior \cite{SundararajanTY17}. In computer vision, gradient-based localization methods have also been used to interpret image captioning, visual question answering models, and identify dataset biases \cite{Selvaraju_2017_ICCV}.
Gradient methods have also been used to generate global explanations: Average Gradient Outer Product (AGOP) matrices, which captures the directions in input space along which a model varies most on average across all individuals, have recently been used to explain forecasting models~\cite{hui2026explaining}.
\subsection{Multiplicity and Regret}
In a probabilistic classification task, we would like a model that outputs probabilities $f\colon\mathcal X \rightarrow [0,1]$, but we can
only train it from observed labels: events that are a single draw of the underlying stochasticity. Given the underlying model, we can redraw the labels by sampling from the Bernoulli distribution 
\[y_i^{(k)} \sim \text{Ber}(f(\vec x_i)), \quad k=1,\ldots,K.\]
With this new set of observed label, we construct new datasets $\mathcal D^{(k)} = \{(\vec x_i,y_i^{(k)})\}_{i=1}^n$ and obtain new classifier $f^{(k)}$ and therefore also new feature importance vector $\left(\phi_{1}(\vec x_i,f^{(k)}),\ldots, \phi_{d}(\vec x_i,f^{(k)})\right)$. With this procedure we receive a new feature importance vector for each draw $k\in \{1,\ldots,K\}$ of new labels.\par

Regret describes the change in the outcome, if the training labels had come out differently, but consistently with the same underlying probabilities. The source of the variation is the stochasticity of the observed labels as in~\cite{george2025observational}. But, while~\cite{george2025observational} studies the regret with respect to the predicted probabilities, we are interested here in the change of the feature importance $\phi_j(\vec x_i,f)$. We study here different regret metrics that quantify the variation of these feature importance vectors across iterations. This may be \emph{feature specific}, i.e., produce a vector of regret values, one for each feature, or be \emph{aggregate}, i.e., produce a single regret value for the individual.\par

Since the underlying model is not accessible in the application, we use the first model $\hat f$, which is learned from the initial given data to approximate the true model $\hat f\approx f_{\bm \theta^*}$. We use this approximation $\hat f$ as a proxy to resample the labels ourselves in every iteration $k$. We visualize our framework in Figure~\ref{fig:methodology_figure} and outline the procedure in Algorithm~\ref{alg:obs_regret}.
\begin{algorithm}[htb]
\caption{Estimating the observational explanation regret $\widehat R_j^{\mathrm{obs},\phi} \approx R^{\mathrm{obs},\phi}_j$}
\label{alg:obs_regret}
\begin{algorithmic}[1]
    \Require Training data $\mathcal D = \{(\vec x_i,y_i)\}_{i=1}^n$, explanation metric $\phi_j$, resampling number $K$.
    \Ensure Estimates $\widehat R_j^{\mathrm{obs},\phi}(\vec x_i)$ for $i=1,\dots,n$ and
        $j = 1,\dots,d$.
    \State Fit $f_{\bm \theta^*}$ on $\mathcal D$ via~\eqref{eq:MLE} and compute
        $p_i = \mathbb P_{f_{\bm \theta^*}}(Y=1 \mid \vec x_i)$ for $i = 1,\dots,n$.
    \For{$k = 1,\dots,K$}
        \State Draw $y_i^{(k)} \sim \mathrm{Bernoulli}(p_i)$ independently for $i=1,\dots,n$.
        \State Fit $f^{(k)}$ on $\mathcal D^{(k)} = \{(\vec x_i,  y^{(k)}_i)\}_{i=1}^n$
            via~\eqref{eq:MLE}.
        \State Compute $\phi_j(\vec x_i, f^{(k)})$ for all $i = 1,\dots,n$ and
            $j = 1,\dots,d$.
    \EndFor
    \State For all $i$ and $j$, compute the sample variance
    \[
        \widehat R_j^{\mathrm{obs},\phi}(\vec x_i)
        = \Var_k \Big( \phi_j(\vec x_i, f^{{(k)}})
          \Big),
        \quad
        i=1,\ldots, n.
    \]
\end{algorithmic}%
\end{algorithm}%
\subsection{Regret Metrics}
The \textit{prediction regret}, which measures regret for function prediction (as in \cite{george2025observational}), is defined by
\begin{equation}\label{eq:george_regret}
R^{\text{obs}}_{\text{pred}} (\vec x_i) \coloneqq \Var_k f^{(k)}(\vec x_i).
\end{equation}
To study explanation, we use the following \textit{explanation regret} metrics in this study:
    \begin{enumerate}
        \item \textbf{Per-feature variance.}
        A per-feature regret measure. For each feature $j$, we set 
        \begin{equation}\label{eq:R_j_obs}
        R^{\text{obs},\phi}_j(\vec x_i)\coloneqq\Var_{k}(\phi_{j}(\vec  x_i,f^{(k)})).
        \end{equation}
        This measures the variation of the importance of feature $j$ across iterations.
        \item \textbf{Aggregated regret.}
        An aggregated regret measure. We compute the Euclidean norm ($\ell_2$ norm) to aggregate the per-feature variance as follows
        \[R^{\text{obs},\phi}_{\text{agg}}(\vec x_i)\coloneqq \left\|\left(R^{\text{obs},\phi}_1(\vec x_i),\ldots,R^{\text{obs},\phi}_d(\vec x_i)\right)\right\|_2 = \sqrt{\sum_{j=1}^{d}
\left[\operatorname{Var}_k\left(\phi_j(\vec x_i, f^{(k)})\right)\right]^2}.\]
         This provides a single measure of overall explanation instability of a model's feature explanations for observation \(\bm x_i\) across iterations.
        \item \textbf{Similarity regret.}
        For each iteration, we compute the cosine similarity of the $k^{th}$ feature importance vector with the feature importance vector of the original model,\[S_k\coloneqq \frac{\left\langle \phi(\vec x_i,f^*), \phi\left(\vec x_i,f^{(k)}\right)\right\rangle }{\|\phi(\vec x_i,f^*)\|_2\, \|\phi\left(\vec x_i,f^{(k)}\right)\|_2}.\]
         We then define 
         \begin{equation}\label{eq:similarity_regret}
         R_{\text{sim}}^{\text{obs},\phi}(\vec x_i)\coloneqq \Var_k\left(S_k(\vec x_i)\right).
         \end{equation}
         This measures the variation in the direction of the explanation vector across iterations.\par
         The variance of the cosine similarity is equal to
\[
R_{\text{sim}}^{\text{obs},\phi}(\vec x_i) =  \vec c_*^\top \Cov_k \left(\frac{\phi(\vec x_i,f^{(k)})}{\norm{\phi(\vec x_i,f^{(k)})}}\right)\vec c_*,\quad \text{ where }
\vec c_* = \frac{\phi(\vec x_i,f^*)}{\norm{\phi(\vec x_i,f^*)}}
\]
and $\Cov$ is the covariance matrix with respect to the iterations $k$.
\end{enumerate}
We also note that our aggregated regret and similarity regret are only two notions by which to aggregate per-feature explanations into an aggregate per-individual measure. Other notions could also be useful objects of study. 

For the Rashomon notion of regret as in~\cite{marx2020predictive}, given a tolerance $\epsilon > 0$, the \emph{Rashomon set} is the set of all
models whose empirical loss is within $\epsilon$ of the optimum,
\begin{equation}\label{eq:rashomon_set_general}
    \mathcal S_\epsilon \coloneqq \big\{ \bm \theta\in\Theta :  \ell(\bm \theta) \le \ell(\bm \theta^*) + \epsilon \big\}.
\end{equation}
Let $\phi_j(\vec x_i, f_{\bm \theta})\in\mathbb{R}$ be an explanation. The \textit{Rashomon explanation
regret} of individual $i$ and feature $j$ is the range of this explanation over all
near-optimal models,
\begin{equation}\label{eq:rashomon_regret_general}
    R_{j}^{\textup{Rash},\phi}(\vec x_i) \coloneqq \sup_{\bm \theta\in\mathcal S_\epsilon} \phi_j(\vec x_i, f_{\bm \theta})
    - \inf_{\bm \theta\in\mathcal S_\epsilon} \phi_j(\vec x_i, f_{\bm \theta}) .
\end{equation}
It measures how much the explanation for individual $i$ can change across models that are
indistinguishable in training performance. If $\mathcal S_\epsilon$ is compact and
$\bm \theta\mapsto\phi_j(\vec x_i,f_{\bm \theta})$ is continuous, the supremum and infimum are
attained, and $R_j^{\textup{Rash}}(\vec x_i)<\infty$.
\section{Theoretical Analysis}
In this section, we study explanation regret from a theoretical perspective. In Section \ref{sec:lin_SHAP} we first show that SHAP degenerates in the case of linear models. We then derive a general formula for the observational explanation regret in Section~\ref{sec:theoy_gen} and specialize it to logistic regression with gradient-based explanations. Finally, we introduce and analyze the Rashomon regret in Section~\ref{sec:rashomon}. Proofs and computations are provided in Appendix~\ref{app:proofs}.
\subsection{SHAP is Degenerate for Linear Models}\label{sec:lin_SHAP}
 We begin with a simple setting studying SHAP applied logistic regression models, as is used in practice \cite{ponce2024practical, kesgin2025beyond, pazaras2026first, levy2022machine}. Let $f_{\bm \theta}(\vec x) = \sigma(\bm \theta^\top \vec x + \vec b)$ be a
logistic regression model. Under the independent-features assumption, and a linear model $f(\vec x) = \bm \theta^\top \vec x $, the linear SHAP value for feature $j$ and individual $i$ under a model with coefficients $\bm \theta$ is $\phi_j(x_i,f_{\bm \theta}) = \theta_j(x_{ij} -
\bar{x}_j)$, where $\bar{x}_j = \E x_j$ on the dataset. Because the features $x_j$ are fixed across resamples, only labels are
redrawn, the observational explanation regret for individual $i$ and feature $j$
is
\[
    R_j^{\textup{obs},\phi}(x_i)
    = \Var_k\!\bigl(\theta_j^{(k)}\bigr)\;\cdot\;(x_{ij} - \bar{x}_j)^2.
\]
The first factor, $\Var_k(\theta_j^{(k)})$, is a constant shared by all individuals: it
depends on the dataset and the resampling procedure, but not on~$x_i$. The second
factor is purely geometric. Consequently, the ranking of individuals by
explanation regret is entirely determined by $(x_{ij} - \bar{x}_j)^2$, their
squared deviation from the feature mean.

This is a meaningful negative result. It means that in the independent linear case,
SHAP explanation regret carries no information about an individual beyond
what distance-from-mean already tells us. It does not interact with the model's
uncertainty about a specific person's outcome, in contrast the prediction regret
from \cite{george2025observational} which has both a probability factor
(capturing label noise) and a leverage factor (capturing geometric isolation). The
SHAP explanation regret loses the probability factor entirely. The fairness implications are
similarly mechanical: any demographic group whose features sit further from the
population mean will automatically show higher regret, regardless of whether the
model treats them differently. However, this is an implication from the linear model assumption. For more general models, the explanation regret with respect to the SHAP values might carry more regret information.  
\subsection{A General Formula for Observational Explanation Regret}\label{sec:theoy_gen}
Let $f_{\bm \theta}$ be a model parameterized by vector $\bm \theta \in \mathbb{R}^D$,
estimated by maximum likelihood~\eqref{eq:MLE}. Denote the true parameters by
$\bm \theta^*$ and the empirical risk minimizer by $\hat{\bm \theta}$. Under standard
regularity conditions, the MLE is asymptotically normal,
\begin{equation}\label{eq:asymp-normal}
    \hat{\bm \theta} \xrightarrow{} \mathcal{N}\!\bigl(\bm \theta^*,\, \vec{H}^{-1}\bigr),
\end{equation}
where $\vec{H} = \nabla^2_{\bm \theta}\,\mathcal{\ell}(\bm \theta^*)$ is the Hessian of the
empirical loss at the optimum.

Let $\phi_j(\vec{x}_i, f_{\bm \theta})$ be an explainability measure for feature $j$ and
individual $i$, differentiable in $\bm \theta$. The observational explanation regret is defined in~\eqref{eq:R_j_obs}. Using the multivariate Delta Method,~\cite[Chapter 3]{vandervaart1998}, \cite[Section D.2.]{greene2018},
applied to~\eqref{eq:asymp-normal}, it holds
\begin{equation}\label{eq:regret-general}
    R_j^{\mathrm{obs}}(\vec{x}_i)
    \approx
    \bigl[\nabla_{\bm \theta}\,\phi_j(\vec{x}_i, f_{\bm \theta^*})\bigr]^\top
    \vec{H}^{-1}
    \bigl[\nabla_{\bm \theta}\,\phi_j(\vec{x}_i, f_{\bm \theta^*})\bigr].
\end{equation}
This approximation holds for any differentiable explainability measure $\phi_j$ and any
regular parametric model. The matrix $\vec{H}$ is the Fisher information of the model in
use and is not restricted to a particular model class.
\subsubsection*{Specialization to Logistic Regression and Gradient-Based Explanations}
For logistic regression $f_{\bm \theta}(\vec x) = \sigma(\bm \theta^\top \vec x)$ with gradient-based
feature importance, the gradients with respect to $\bm \theta$ can be calculated easily, such that we receive the closed form approximation for the observational explanation regret, 
\begin{equation}\label{eq:R_obs_j_grad}
    R_j^{\textup{obs}}(\vec x_i) 
    \approx     \big[ p_i(1 - p_i) \big]^2 \Big( \theta_j^*(1 - 2p_i) \vec x_i + \vec e_j \Big)^\top \vec H^{-1} \Big( \theta_j^*(1 - 2p_i) \vec  x_i + \vec e_j \Big).
\end{equation}
See Appendix~\ref{app:proofs} for the detailed calculation. For comparison, in the same setting of logistic regression, the prediction regret from~\cite{george2025observational} is
\begin{equation*}
    R^{\text{obs}}_{\text{pred}}(\vec x_i) = [p_i(1-p_i)]^2\vec x_i^\top \vec H^{-1}\vec x_i.
\end{equation*}
Note that both expressions have the factor $[p_i(1-p_i)]^2$, so there is some level of shared information, which is maximized at $p_i=0.5$, and both expressions completely vanish at $p_i=0$ and $p_i=1$. Our quadratic form~\eqref{eq:R_obs_j_grad} for the explanation regret has an upper bound, which we show in the following.
\begin{theorem}\label{thm:regret-bound}
Let $f_{\bm \theta}(\vec x) = \sigma(\bm \theta^\top \vec x)$ be a logistic regression model with
true parameter $\bm \theta^* \in \mathbb{R}^d$, trained on $\vec x_1,\dots,\vec x_N \in \mathbb{R}^d$.
Let $p_k = \sigma(\bm \theta^{*\top}\vec x_k)$ and assume that the Fisher information matrix $\vec H$
is positive definite. For $i\in\{1,\dots,N\}$ and a feature $j\in\{1,\dots,d\}$ let
\[
    \widetilde R_j^{\mathrm{obs}}(\vec x_i) := \big[p_i(1-p_i)\big]^2\,
    \vec v_i^\top \vec H^{-1}\vec v_i,
    \qquad
    \vec v_i \coloneqq \theta^*_j(1-2p_i)\,\vec x_i + \vec e_j ,
\]
be the Delta-method approximation of the observational explanation regret of the
gradient-based explanation from~\eqref{eq:R_obs_j_grad}.
Then there is the upper bound
\[
    \widetilde R_j^{\mathrm{obs}}(\vec x_i)
    \le
    2\,[p_i(1-p_i)] \left((\theta^*_j)^2\, (1-2p_i)^2
    +p_i(1-p_i)\,(\vec H^{-1})_{jj}\right) .
\]
\end{theorem}
\begin{remark}\label{rem:maxima_of_regret}
We want to analyze in which cases the explanation regret is large. 
The right-hand side of Theorem~\ref{thm:regret-bound} depends on $p_i$ only through
$c \coloneqq  p_i(1-p_i)\in[0,\tfrac14]$, since $(1-2p_i)^2 = 1-4c$. It equals
$F(c) = 2\big((\theta^*_j)^2 c - (4(\theta^*_j)^2 - (\vec H^{-1})_{jj})\,c^2\big)$ and is therefore
symmetric about $p_i = \tfrac12$. If $(\vec H^{-1})_{jj} \ge 2(\theta^*_j)^2$, then $F$ is
nondecreasing on $[0,\tfrac14]$, and the bound is maximal at $p_i = \tfrac12$ with value
$\tfrac18(\vec H^{-1})_{jj}$. If $(\vec H^{-1})_{jj} < 2(\theta^*_j)^2$, then $F$ is strictly
concave with maximizer $c^* = (\theta^*_j)^2 / \big(2(4(\theta^*_j)^2 - (\vec H^{-1})_{jj})\big) < \tfrac14$,
and the bound attains its maximum
\[
    \frac{(\theta^*_j)^4}{2\big(4(\theta^*_j)^2 - (\vec H^{-1})_{jj}\big)}
    \quad\text{at}\quad
    p_i = \frac12 \pm \frac12\sqrt{\frac{2(\theta^*_j)^2 - (\vec H^{-1})_{jj}}{4(\theta^*_j)^2 - (\vec H^{-1})_{jj}}} ,
\]
while $p_i=\tfrac12$ becomes a local minimum. In both cases, the maximizers lie in
$\big[\tfrac12 - \tfrac{1}{2\sqrt2},\, \tfrac12 + \tfrac{1}{2\sqrt2}\big] \approx [0.146,\, 0.854]$,
with the outer endpoints approached as $(\vec H^{-1})_{jj}/(\theta^*_j)^2 \to 0$. Thus the bound is
largest for individuals with intermediate predicted probabilities, and the exact location is
governed by the ratio of the parameter uncertainty $(\vec H^{-1})_{jj}$ to the squared weight
$(\theta^*_j)^2$.
\end{remark}
\subsection{The Rashomon Regret}\label{sec:rashomon}
A second-order Taylor expansion of the loss function gives
$\mathcal \ell(\bm \theta) = \mathcal \ell(\bm \theta^*) + \tfrac12(\bm \theta-\bm \theta^*)^\top\vec H(\bm \theta-\bm \theta^*)
+ o(\|\bm \theta-\bm \theta^*\|^2)$, so the set of models whose loss is within $\epsilon^2/2$ of the
optimum is locally approximated by the ellipsoid
\begin{equation}\label{eq:rashomon_set}
    \mathcal{S}_\epsilon = \Big\{ \bm \theta \in \mathbb{R}^d :
    (\bm \theta - \bm \theta^*)^\top \vec H (\bm \theta - \bm \theta^*) \le \epsilon^2 \Big\}.
\end{equation}
Let $\phi_j(\vec x_i, f_{\bm \theta})$ be an explanation of feature $j$ for individual $i$ that is
differentiable in $\bm \theta$ at $\bm \theta^*$. Since $\vec x_i$ is fixed throughout, we abbreviate
$\phi_j(\bm \theta) \coloneqq \phi_j(\vec x_i, f_{\bm \theta})$.
The max-min Rashomon regret is
\begin{equation}\label{eq:rashomon_regret}
    R_j^{\textup{Rash},\phi}(\vec x_i)
    = \max_{\bm \theta \in \mathcal{S}_\epsilon} \phi_j(\bm \theta)
    - \min_{\bm \theta \in \mathcal{S}_\epsilon} \phi_j(\bm \theta).
\end{equation}
With some calculations, which can be found in Appendix~\ref{app:proofs}, we receive
\begin{equation}\label{eq:rash_obs_relation}
    R_j^{\textup{Rash},\phi}(\vec x_i) \approx 2\epsilon \sqrt{R_j^{\textup{obs},\phi}(\vec x_i) }.
\end{equation}
Thus, to first order, the Rashomon regret for explainability is proportional to the standard explanation regret under resampling.
\section{Numerical Experiments}
In this section, we illustrate our theoretical results empirically. We first consider synthetic data, where the data generation is known in Section~\ref{sec:syn}, and then turn to real-world datasets in Section~\ref{sec:real}.
\subsection{Synthetic Experiments}\label{sec:syn}
\begin{figure}[h!]
    \centering
    \captionsetup[subfigure]{justification=centering}
    \begin{subfigure}[t]{0.23\linewidth}
        \centering
   \includegraphics[width=\linewidth]{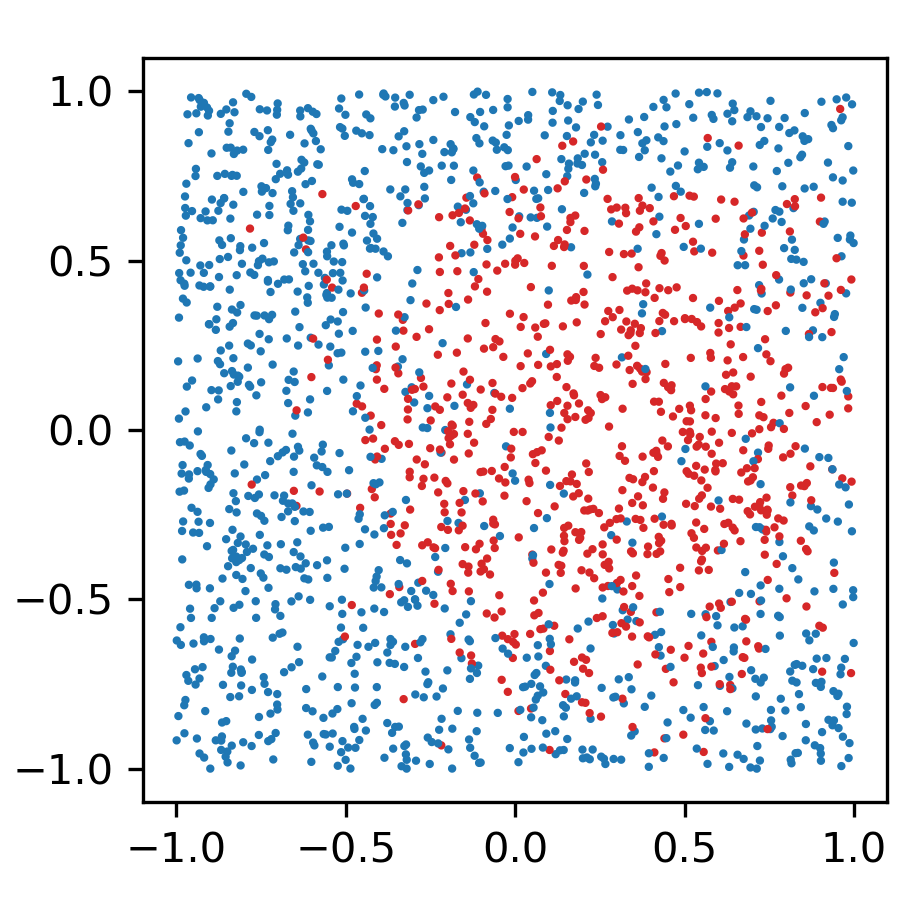}
        \caption{Disk}
        \label{fig:disk}
    \end{subfigure}
    \hspace{0.01\linewidth}
    \begin{subfigure}[t]{0.23\linewidth}
        \centering
        \includegraphics[width=\linewidth]{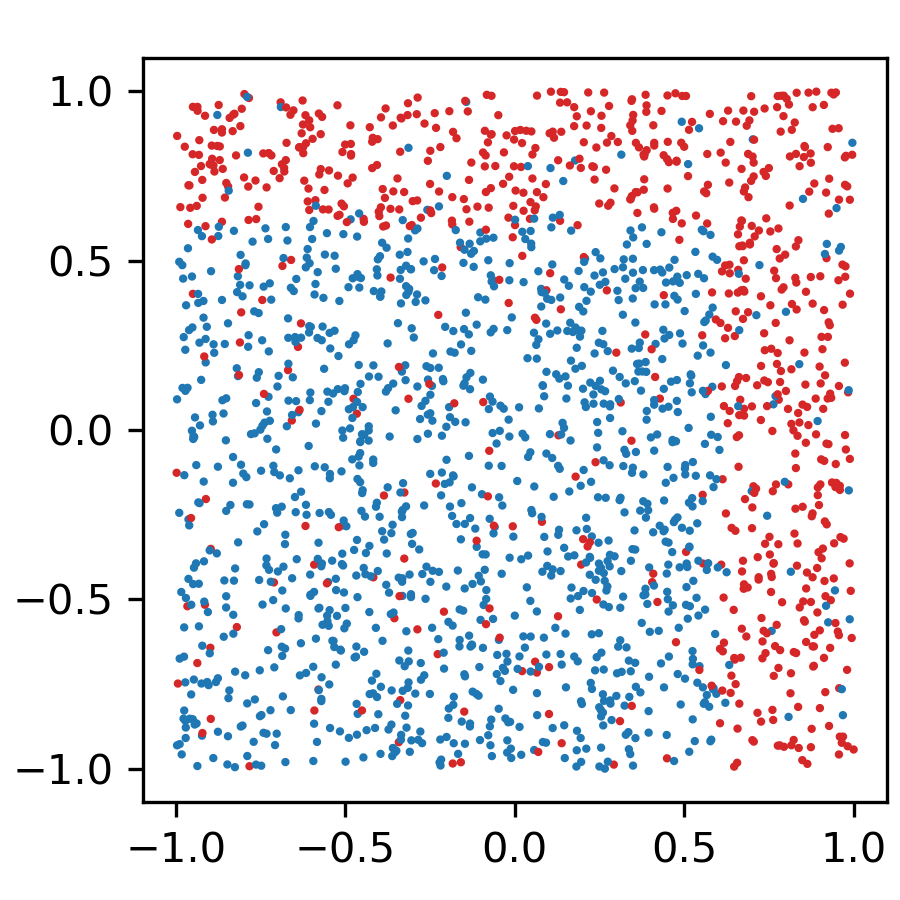}
        \caption{Square}
        \label{fig:or_gate}
    \end{subfigure}
    \hspace{0.01\linewidth}
    \begin{subfigure}[t]{0.23\linewidth}
        \centering
        \includegraphics[width=\linewidth]{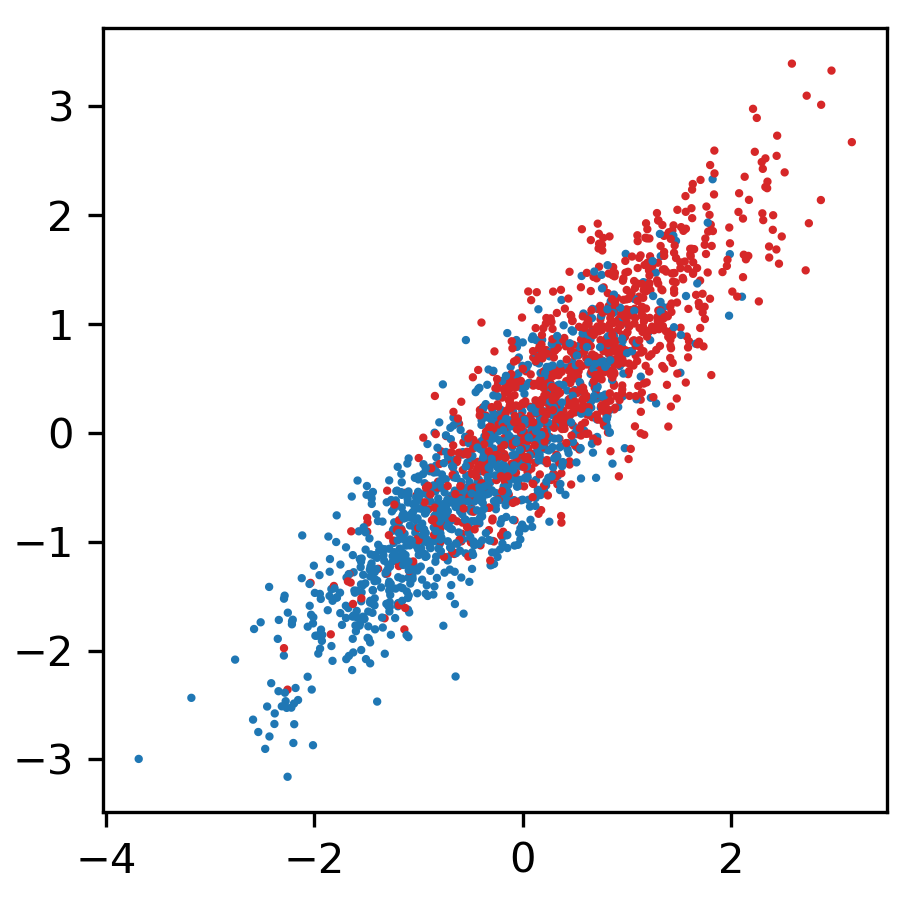}
        \caption{Correlated features, $\rho=0.9$}
        \label{fig:corr_data}
    \end{subfigure}
    \hspace{0.01\linewidth}
    \begin{subfigure}[t]{0.23\linewidth}
        \centering
        \includegraphics[width=\linewidth]{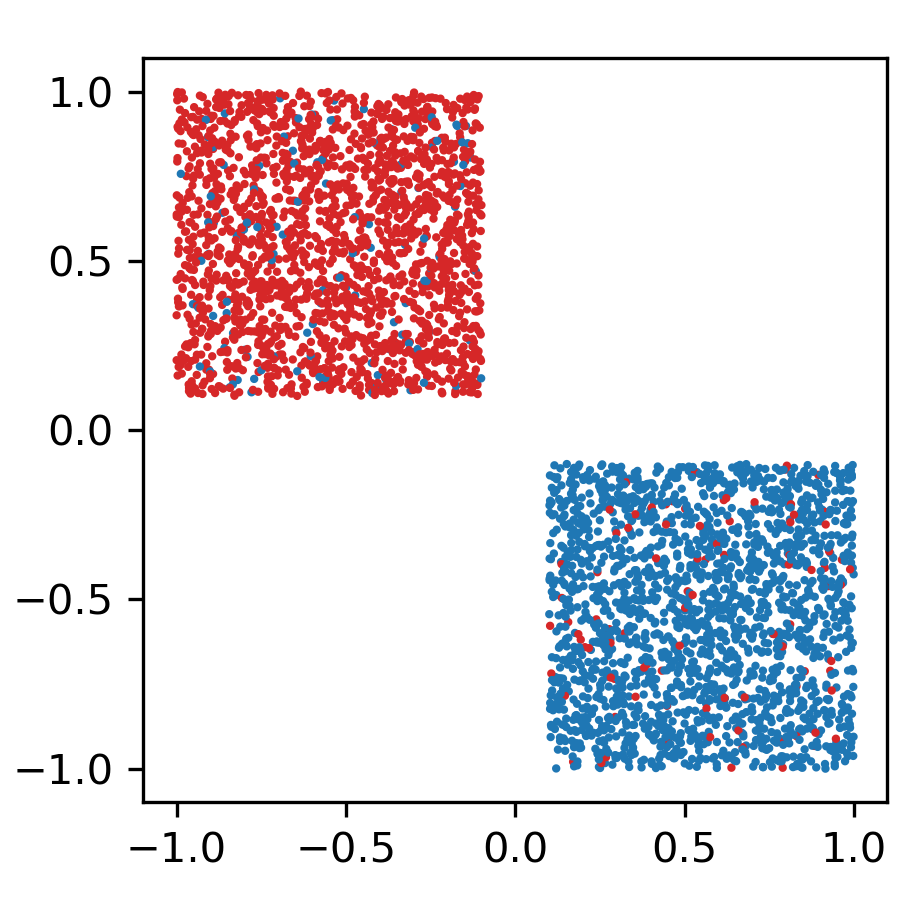}
        \caption{Rashomon, label noise $0.05$}
        \label{fig:rashomon}
    \end{subfigure}%
    \caption{The four synthetic datasets. (a) and (b) are used to probe how explanation regret relates to prediction regret and the geometry of the decision boundary. (c) and (d) are used to probe how explanation regret relates to the existence of many observationally equivalent decision rules. Negative and positive class observations are labeled in blue and red, respectively.}
    \label{fig:sim_tasks}%
\end{figure}

We consider two main sources of variance in feature attributions across trained classification models:
\begin{enumerate}
    \item The classification rule is clear from the observed data, but due to architecture limitations, the trained models are uncertain when classifying the individual (observation regret), translating into to unstable feature attributions.
    \item The classification rule itself is unclear from the observed data, and hence \emph{many models that achieve similar performance can learn distinct classification rules}. 
\end{enumerate}
To investigate these two relationships, we design four synthetic datasets, two for each source of variance. For the first two datasets, we consider circular and rectangular decision boundaries, and populate the sampled data uniformly in a grid to ensure that the decision rule is evident from the data (see Fig. \ref{fig:disk} and Fig. \ref{fig:or_gate}). We then consider two datasets that contain uncertainty at the model explanation level, due to observational limitations. For this, we consider when the sampled data happens to exhibit highly correlated features, so different models conflate these attributions (see Fig. \ref{fig:corr_data}), as well as the Rashomon counterexample from Marx~\cite{marx2020predictive}, wherein the classification rule is non-identifiable due to the fact that two quadrants are unobserved (see Fig. \ref{fig:rashomon}). The precise data generation processes are below, with $n=2000$ observations for each dataset. 
\begin{enumerate}
    \item \textbf{Disk.} $\vec x\sim\mathrm{Unif}([-1,1]^2)$, $y\sim\mathrm{Bern}(\sigma(\eta))$ with $\eta = 6\big(0.7^2 - (x_1-0.3)^2 - x_2^2\big)$. This generates uniform data with a positive disk in the center. The level of label noise peaks at the center of the circle.
    \item \textbf{Square.} $\vec x\sim\mathrm{Unif}([-1,1]^2)$, $y=\mathbf 1[x_1\ge 0.6 \text{ or } x_2\ge 0.6]$, flipped w.p.\ $0.10$. This generates uniform data for which a large value of either feature alone suffices for the positive class.
    \item \textbf{Correlated.} $x_1=z_1$, $x_2=\rho z_1+\sqrt{1-\rho^2}z_2$ with $z\sim\mathcal N(0,I)$; $y\sim\mathrm{Bern}(\sigma(c_\rho(x_1+x_2)))$, $c_\rho=(1+\rho)^{-1/2}$ fixing signal strength across $\rho$. This generates two clusters oriented along $x_1 = x_2$ with substantial overlap.
    \item \textbf{Rashomon.} Positives in the upper-left quadrant, negatives in the lower-right, with a gap of $0.2$ between the two clusters and a uniform label noise rate $0.05$. This generates clustered data such that any decision boundary between $x_1=0$ or $x_2=0$ fits the data with the same accuracy.
    \end{enumerate}
To study explanation regret, we use  Algorithm~\ref{alg:obs_regret} with $K=200$ resamples (and corresponding model refits) for three classification models:
\begin{enumerate}
    \item\textbf{Logistic.} Logistic regression with only linear features $x_1, x_2$.
    \item \textbf{Quadratic.} Logistic regression with quadratic features $x_1, x_2, x_1^2, x_2^2, x_1x_2$
    \item \textbf{Neural network.} An MLP with hidden layers $(32, 16)$ and regularization $\alpha=10^{-4}$.
\end{enumerate}
We then consider gradient-based feature importance~\eqref{eq:phi-grad} to estimate the explanation regret based on the sensitivity of the model landscapes across trained models according to~\eqref{eq:R_j_obs}. 
\begin{figure}[b!]
    \centering
    \begin{minipage}[c]{0.49\linewidth}
        \begin{subfigure}{\linewidth}
            \centering
            \includegraphics[width=\linewidth]{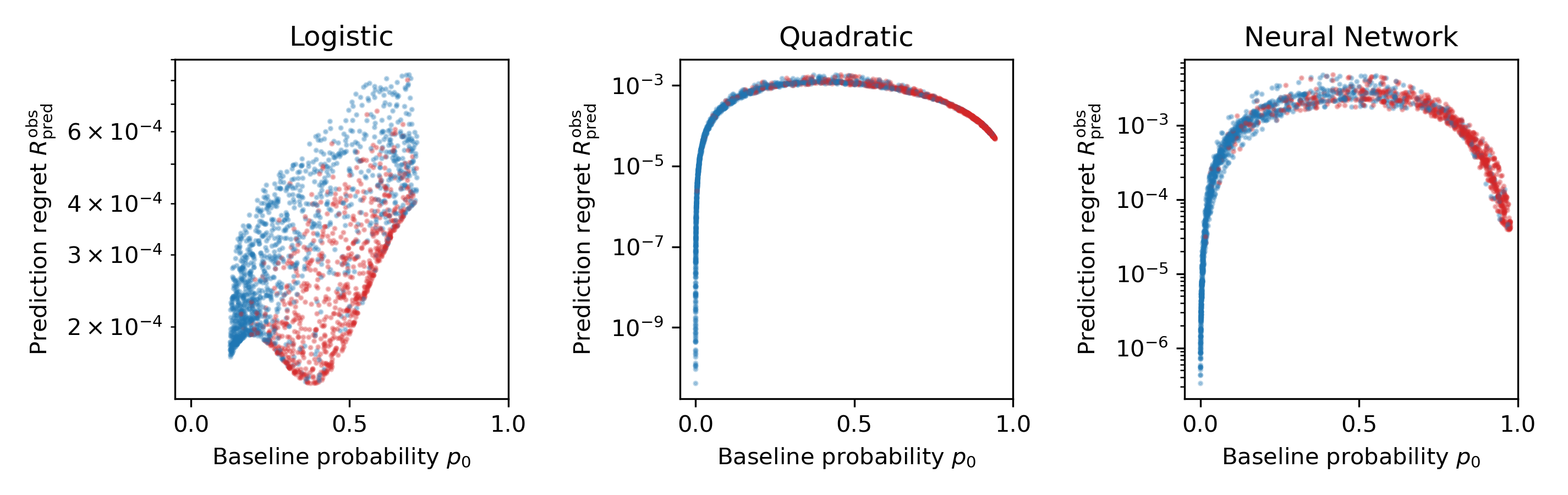}
            \caption{Prediction regret}
            \label{fig:disk_pred_regret}
        \end{subfigure}
        \begin{subfigure}{\linewidth}
            \centering
            \includegraphics[width=\linewidth]{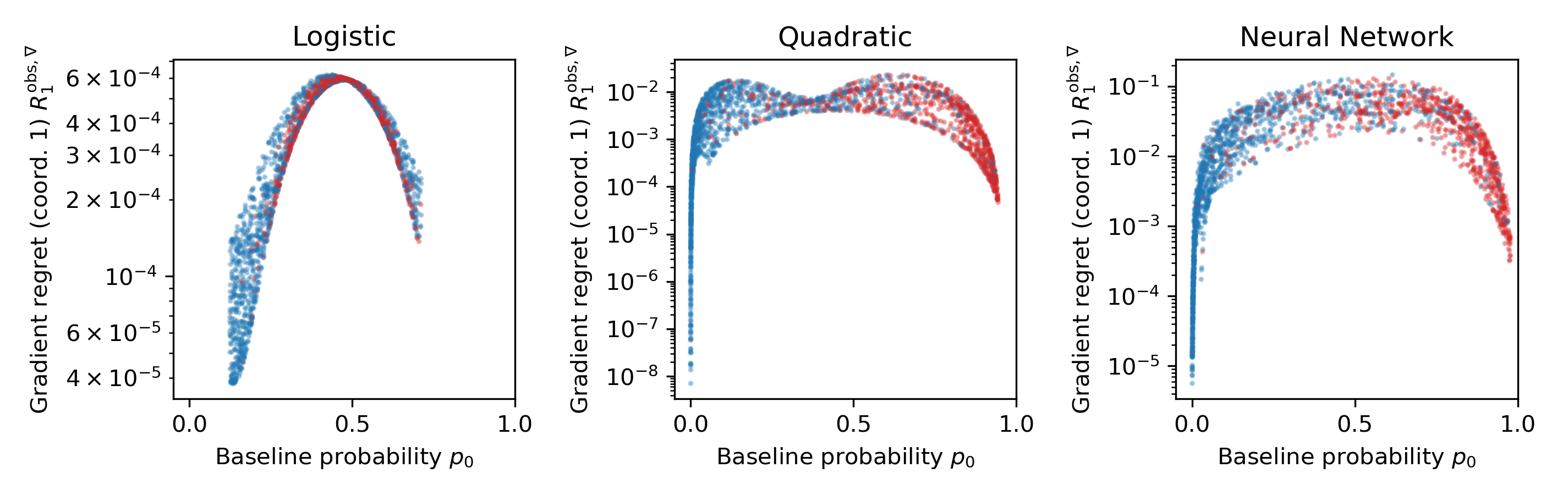}
            \caption{Gradient explanation regret (of first coordinate)}
            \label{fig:disk_regret}
        \end{subfigure}
    \end{minipage}
    \hfill
    \begin{minipage}[c]{0.49\linewidth}
        \begin{subfigure}{\linewidth}
            \centering
            \includegraphics[width=\linewidth]{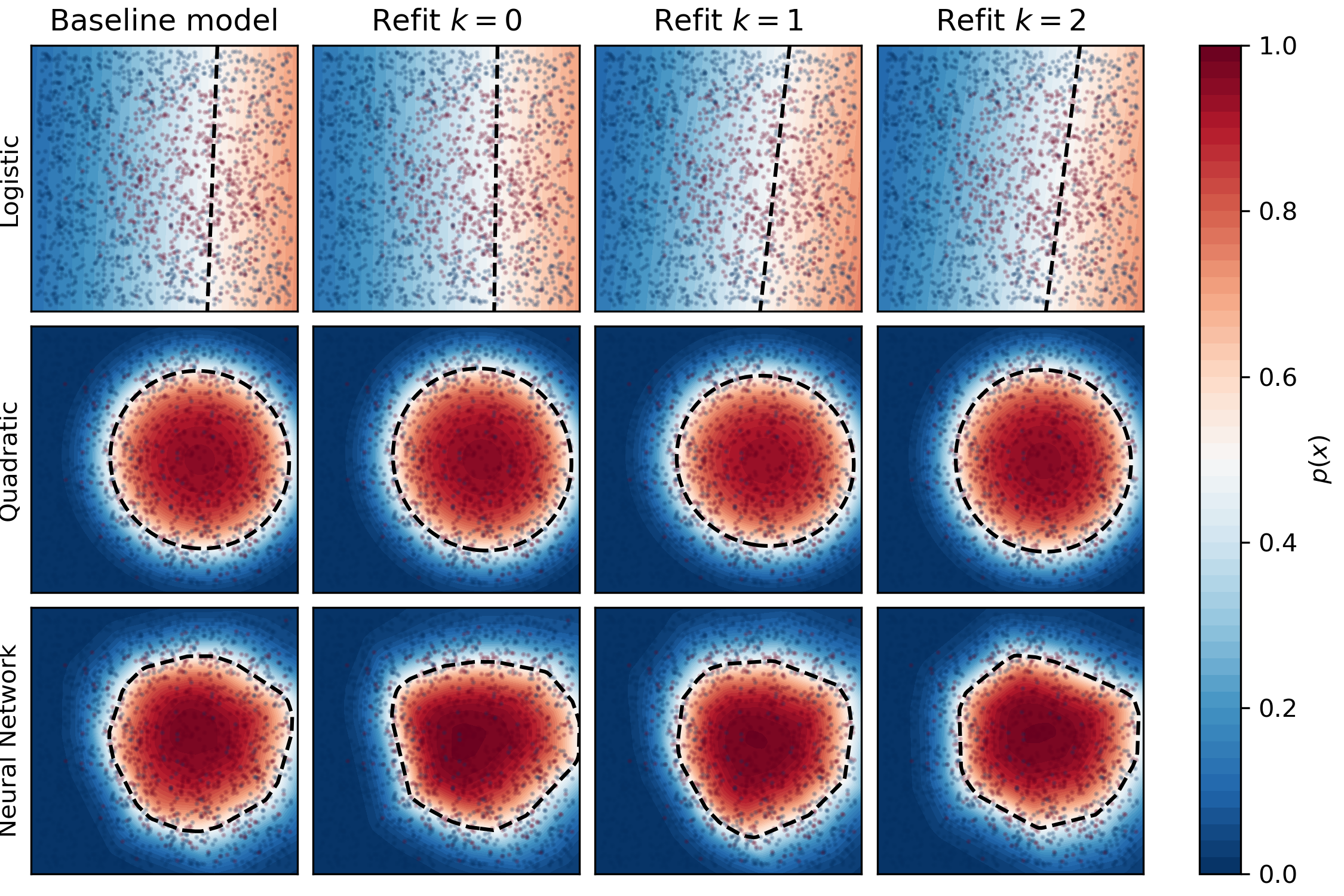}
            \caption{Probability landscapes of trained models}
            \label{fig:disk_gradients}
        \end{subfigure}
    \end{minipage}
    \caption{\textbf{Disk data}: Prediction (a) and explanation regret curves (b) plotted across classification probabilities for disk data; points are colored by their true probabilities. In (c), we plot the prediction landscapes for each baseline model and three of the refit models.}
\end{figure}
\begin{figure}[b!]
    \begin{minipage}[c]{0.49\linewidth}
        \begin{subfigure}{\linewidth}
            \centering
            \includegraphics[width=\linewidth]{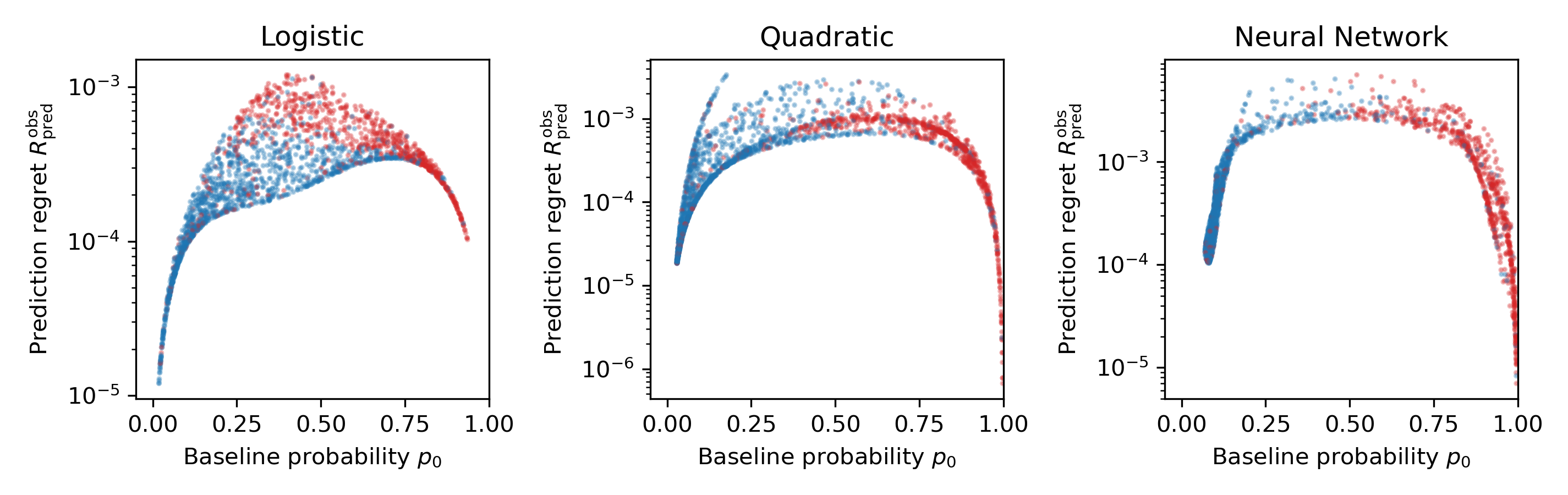}
            \caption{Prediction regret}
            \label{fig:square_pred_regret}
        \end{subfigure}
        \begin{subfigure}{\linewidth}
            \centering
            \includegraphics[width=\linewidth]{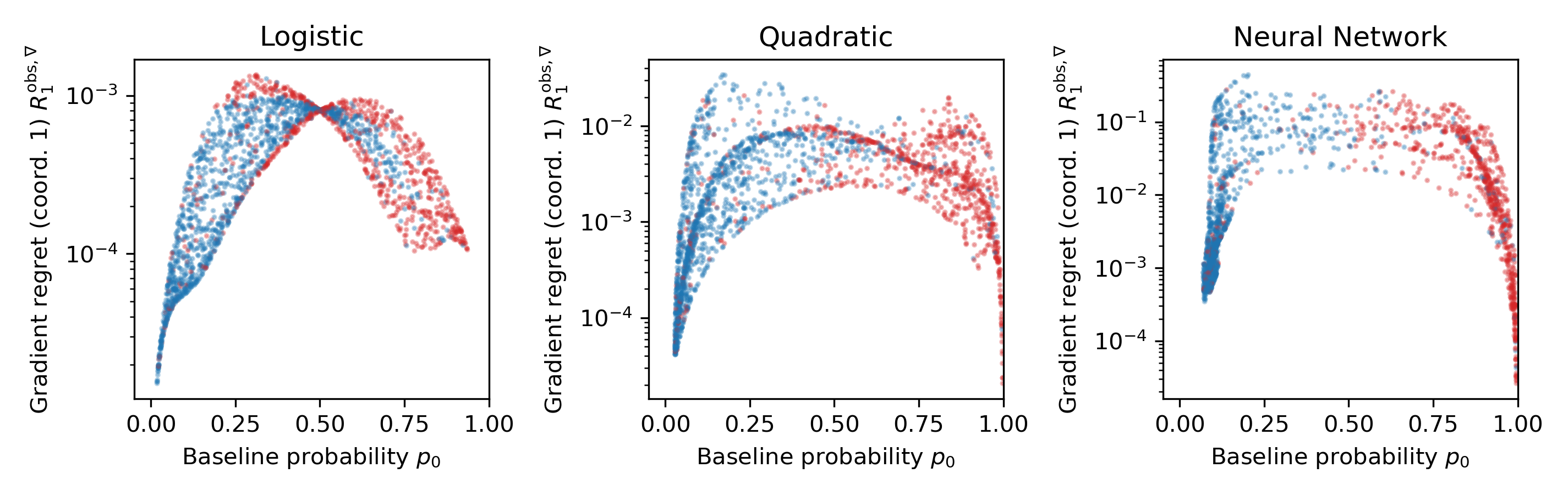}
            \caption{Gradient explanation regret (of first coordinate)}
            \label{fig:square_regret}
        \end{subfigure}
    \end{minipage}
    \hfill
    \begin{minipage}[c]{0.49\linewidth}
        \begin{subfigure}{\linewidth}
            \centering
            \includegraphics[width=\linewidth]{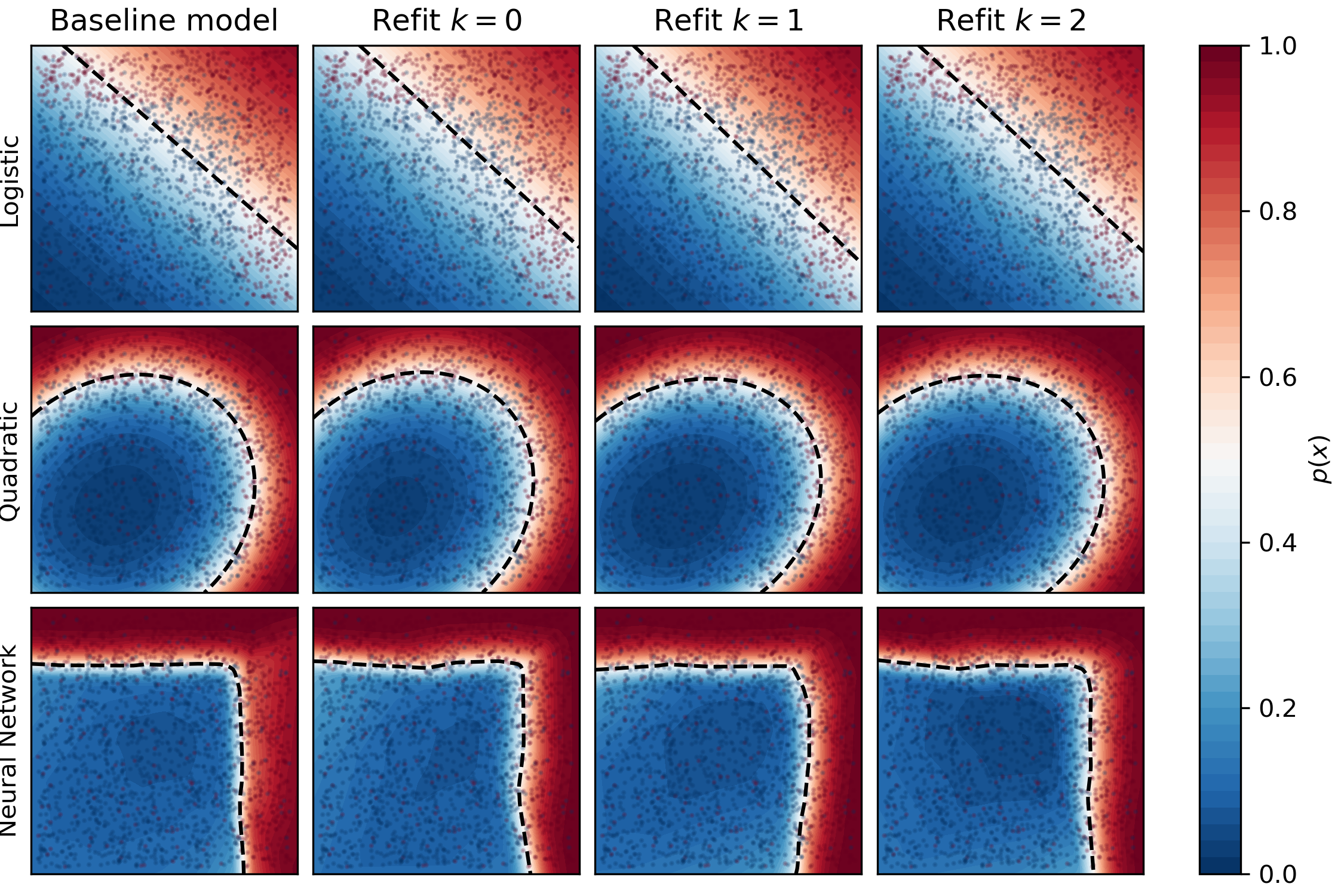}
            \caption{Probability landscapes of trained models}
            \label{fig:square_gradients}
        \end{subfigure}
    \end{minipage}
    \caption{\textbf{Square data}: Prediction (a) and explanation regret curves (b) plotted across classification probabilities for square data; points are colored by their true probabilities. In (c), we plot the prediction landscapes for each baseline model and three of the refit models.}
\end{figure}%
\paragraph{Analysis.} In the first two experiments, the decision boundaries are respectively a circle and a square, neither of which admit a decision boundary that can be captured by a single line. Thus, the logistic model is unable to fit the true boundary (the classification accuracies of the base models are $0.625$ and $0.735$ respectively). In contrast, the quadratic and neural network models approximate the analytic best accuracy for the circular decision boundary by successfully fitting the circular decision boundary, as shown in Fig \ref{fig:disk_gradients}, while also exhibiting significant improvement in accuracy and boundary fitting for the square example (see Fig \ref{fig:square_gradients}). 

Across re-trained models, we observe a large variance in the prediction regret for the logistic model across virtually all predicted probabilities (see \ref{fig:disk_pred_regret} and \ref{fig:square_pred_regret}), whereas the prediction regret $R^{\text{obs}}_{\text{pred}}$ of the better specified quadratic and neural network models focuses the regret along an envelope, which is maximized around individuals classified with $p=0.5$. As expected, we also see a similar trend reflected in the explanation regret $R^{\text{obs},\phi}_j $, which is also high for points near $p=0.5$. These experiments are consistent with the expectation that explanation regret correlates with prediction regret given that the true decision boundary is identifiable from the observed data. Additionally, this is consistent with the asymptotic analysis from Theorem~\ref{thm:regret-bound} and Remark~\ref{rem:maxima_of_regret}, which states that the explanation regret depends on the factor $(p(1-p))^2$ and thus contains points along this envelope, while also having maxima on either side of $p=0.5$ due to the other factors (see \ref{fig:disk_regret} and \ref{fig:square_regret}).

\begin{figure}[!htbp]
    \centering
    \begin{minipage}[c]{0.49\linewidth}
        \begin{subfigure}{\linewidth}
            \centering
            \includegraphics[width=\linewidth]{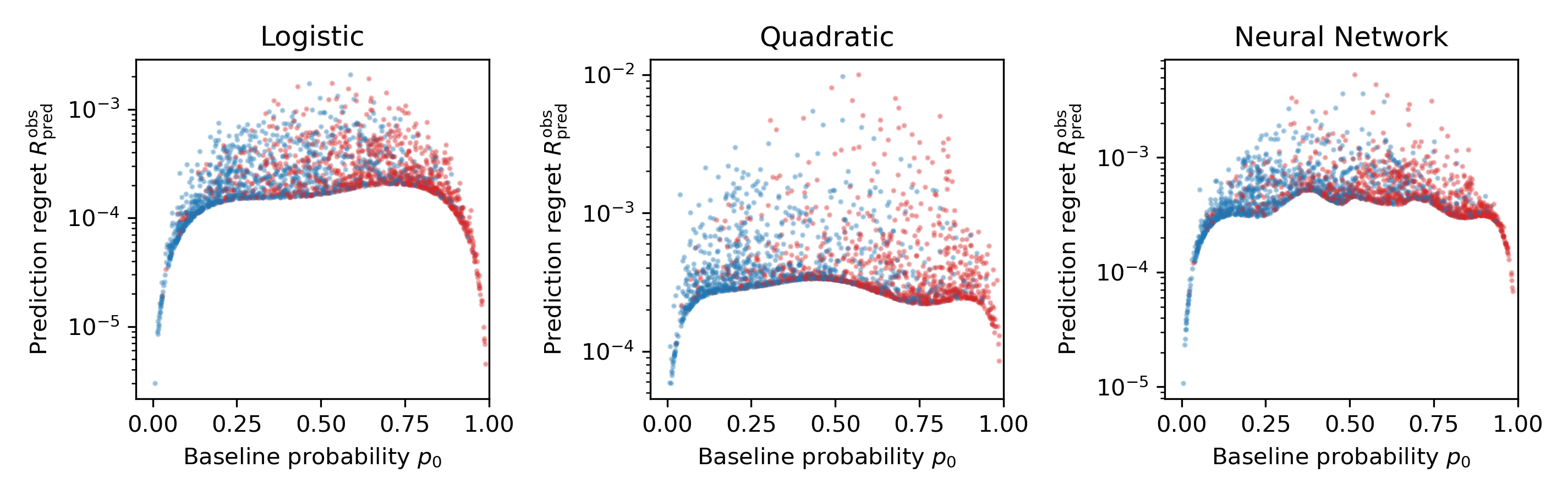}
            \caption{Prediction regret}
            \label{fig:corr_pred_regret}
        \end{subfigure}
        \begin{subfigure}{\linewidth}
            \centering
            \includegraphics[width=\linewidth]{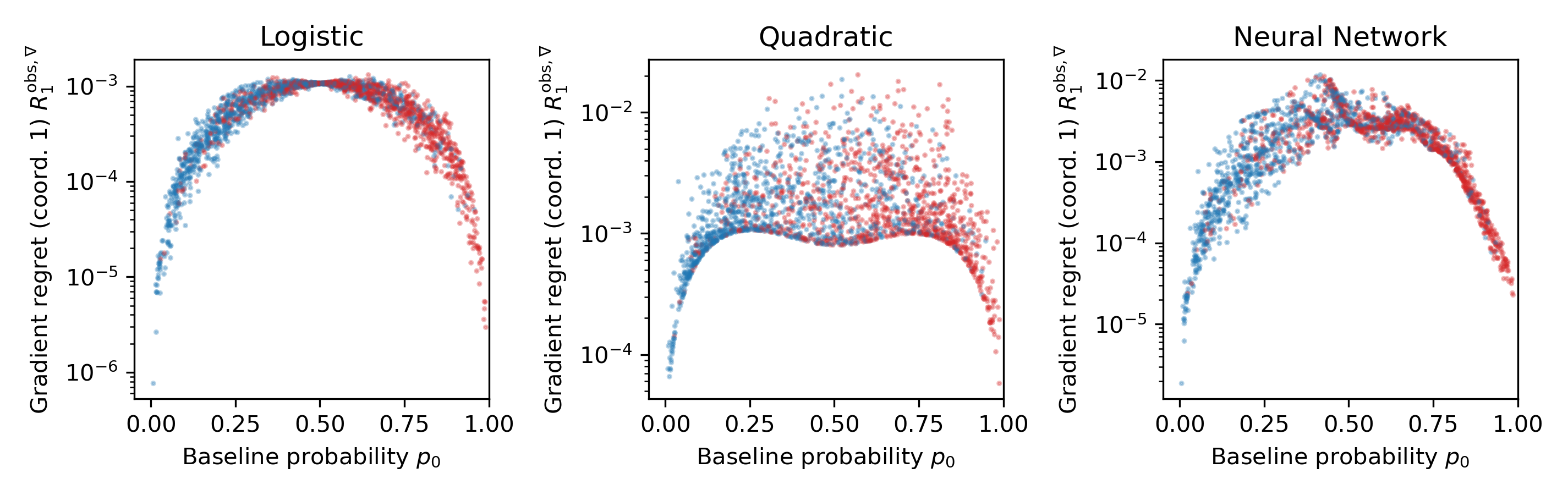}
            \caption{Gradient explanation regret (of first coordinate)}
            \label{fig:corr_regret}
        \end{subfigure}
        \begin{subfigure}{\linewidth}
            \centering
            \includegraphics[width=\linewidth]{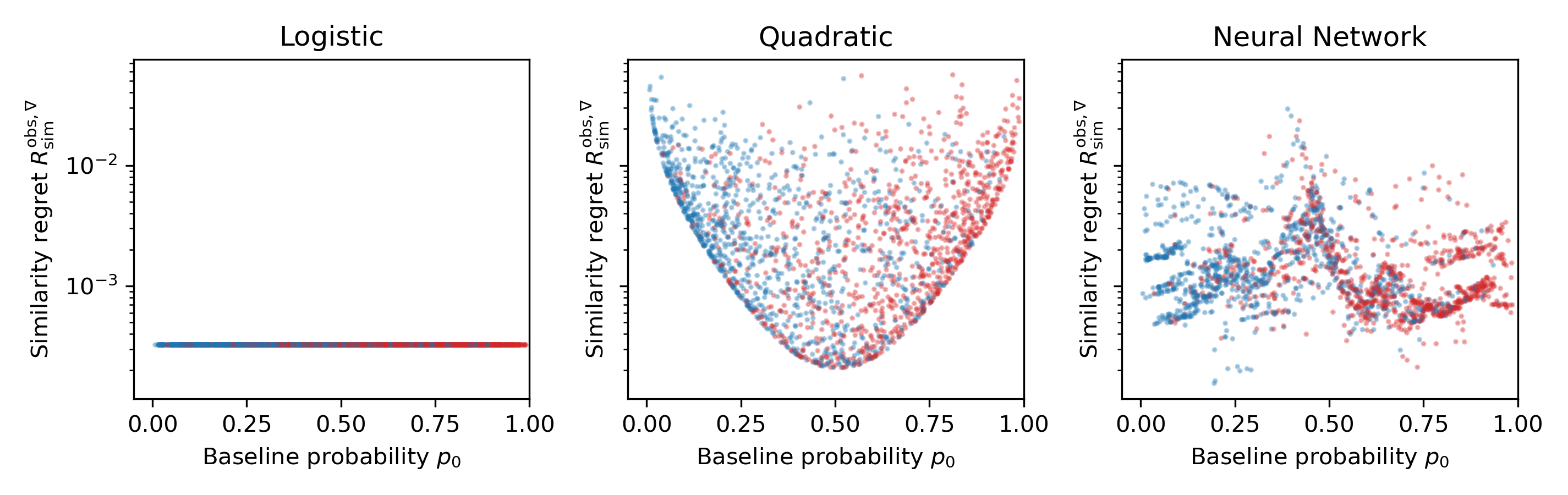}
            \caption{Similarity regret}
            \label{fig:corr_sim_regret}
        \end{subfigure}
    \end{minipage}
    \hfill
    \begin{minipage}[c]{0.49\linewidth}
        \begin{subfigure}{\linewidth}
            \centering
            \includegraphics[width=\linewidth]{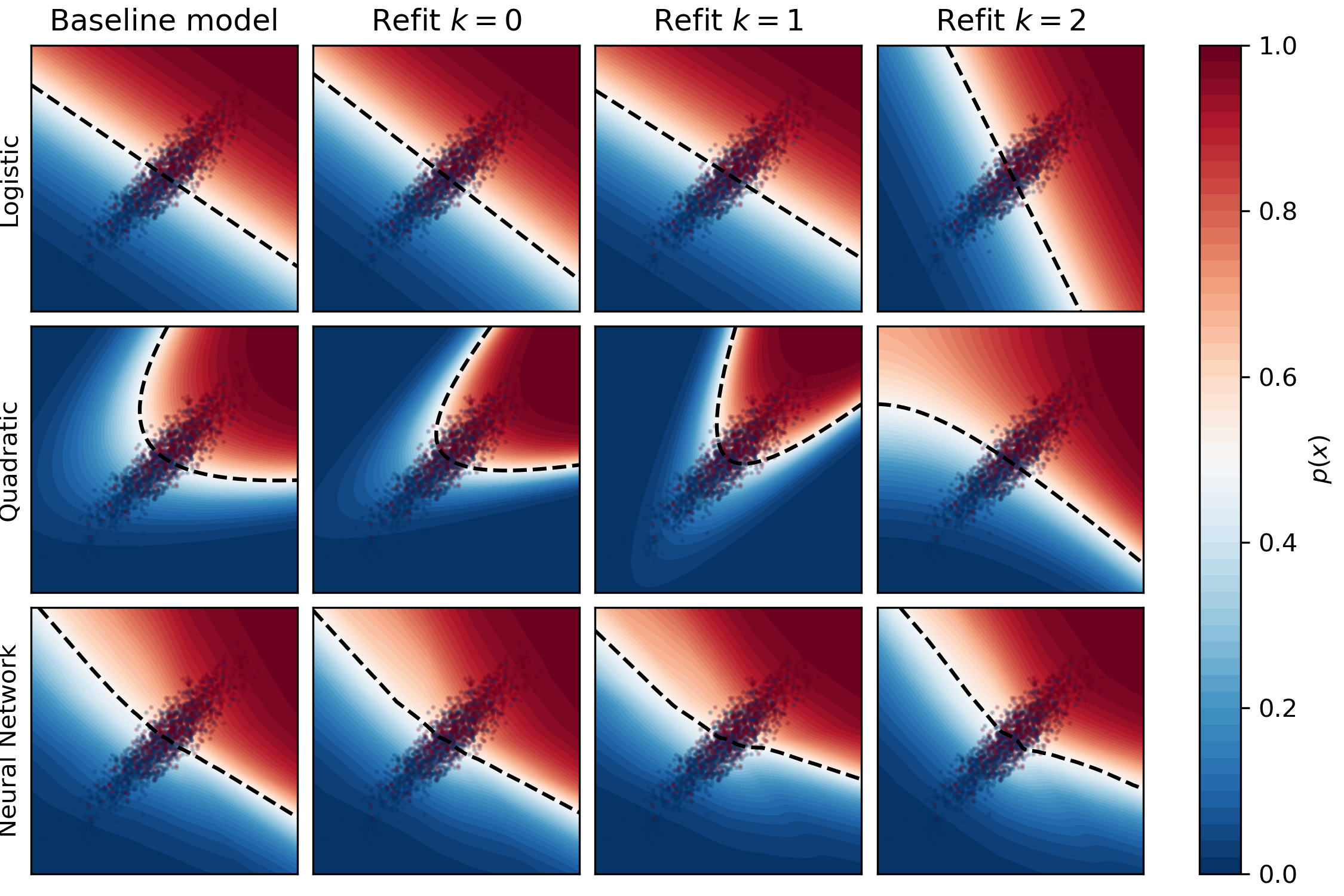}
            \caption{Probability landscapes of trained models}
            \label{fig:corr_gradients}
        \end{subfigure}
    \end{minipage}
    \caption{\textbf{Correlated data}: Prediction (a), gradient explanation regret (b), and gradient similarity regret (c) curves, plotted across classification probabilities for correlated data; points are colored by their true probabilities. In (d), we plot the prediction landscapes for each baseline model and three of the refit models.}
    \end{figure}

\begin{figure}[!htbp]
    \begin{minipage}[c]{0.49\linewidth}
        \begin{subfigure}{\linewidth}
            \centering
            \includegraphics[width=\linewidth]{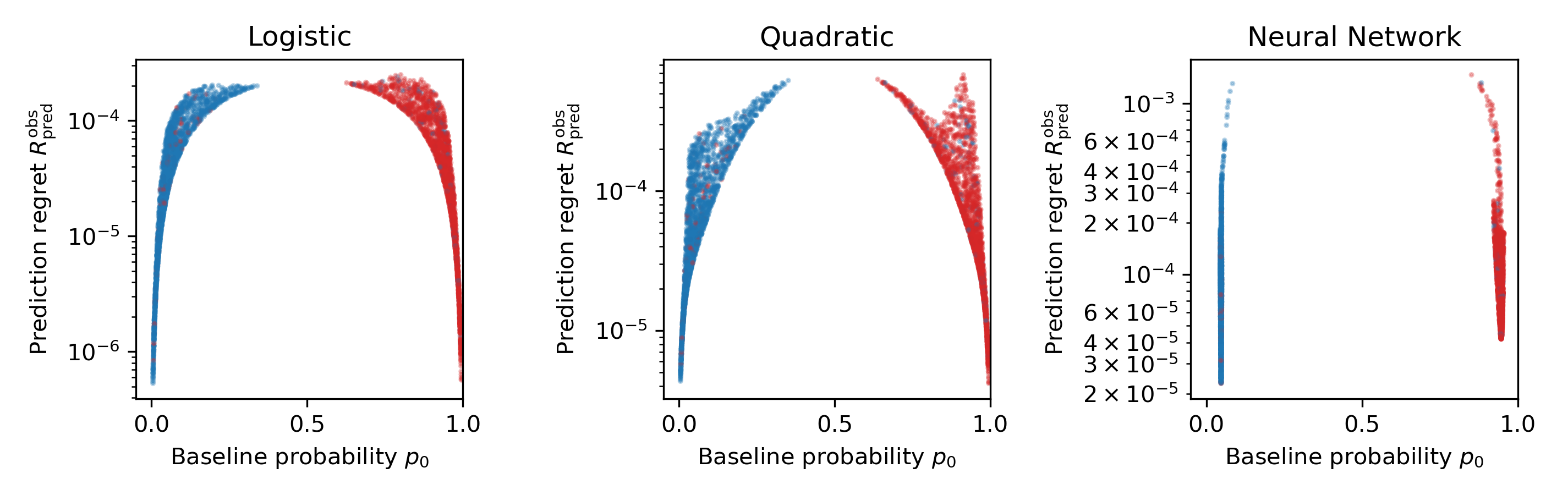}
            \caption{Prediction regret}
            \label{fig:rashomon_pred_regret}
        \end{subfigure}
        \begin{subfigure}{\linewidth}
            \centering
            \includegraphics[width=\linewidth]{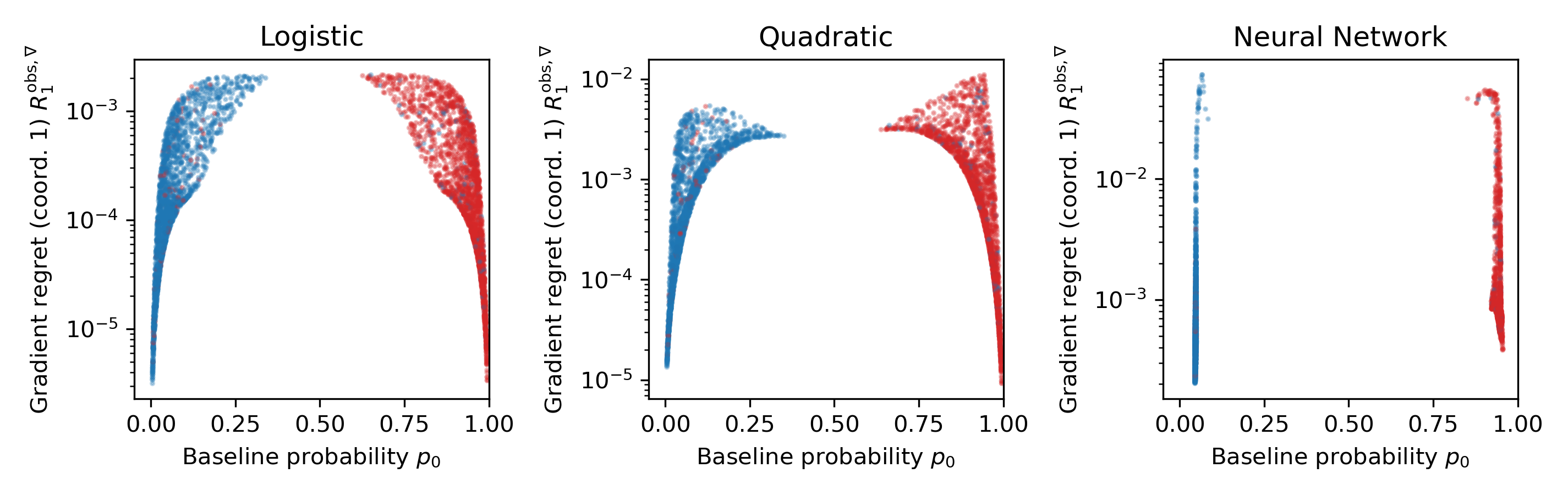}
            \caption{Gradient explanation regret (of first coordinate)}
            \label{fig:rashomon_regret}
        \end{subfigure}
        \begin{subfigure}{\linewidth}
            \centering
            \includegraphics[width=\linewidth]{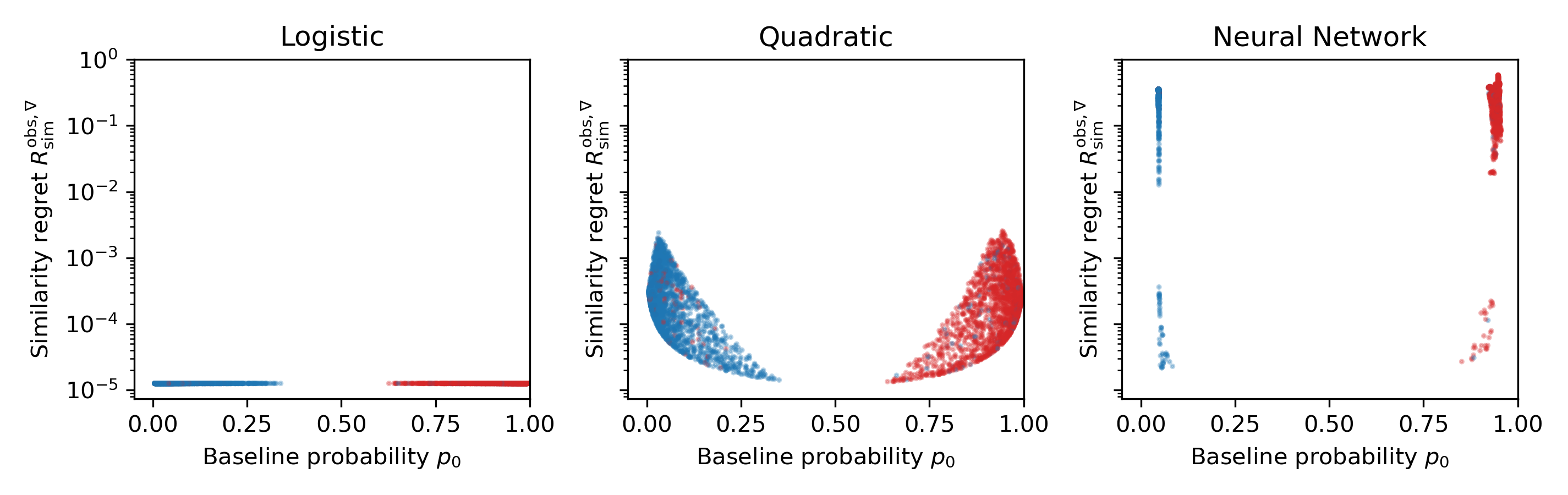}
            \caption{Similarity regret}
            \label{fig:rashomon_sim_regret}
        \end{subfigure}
    \end{minipage}
    \begin{minipage}[c]{0.49\linewidth}
        \begin{subfigure}{\linewidth}
            \centering
            \includegraphics[width=\linewidth]{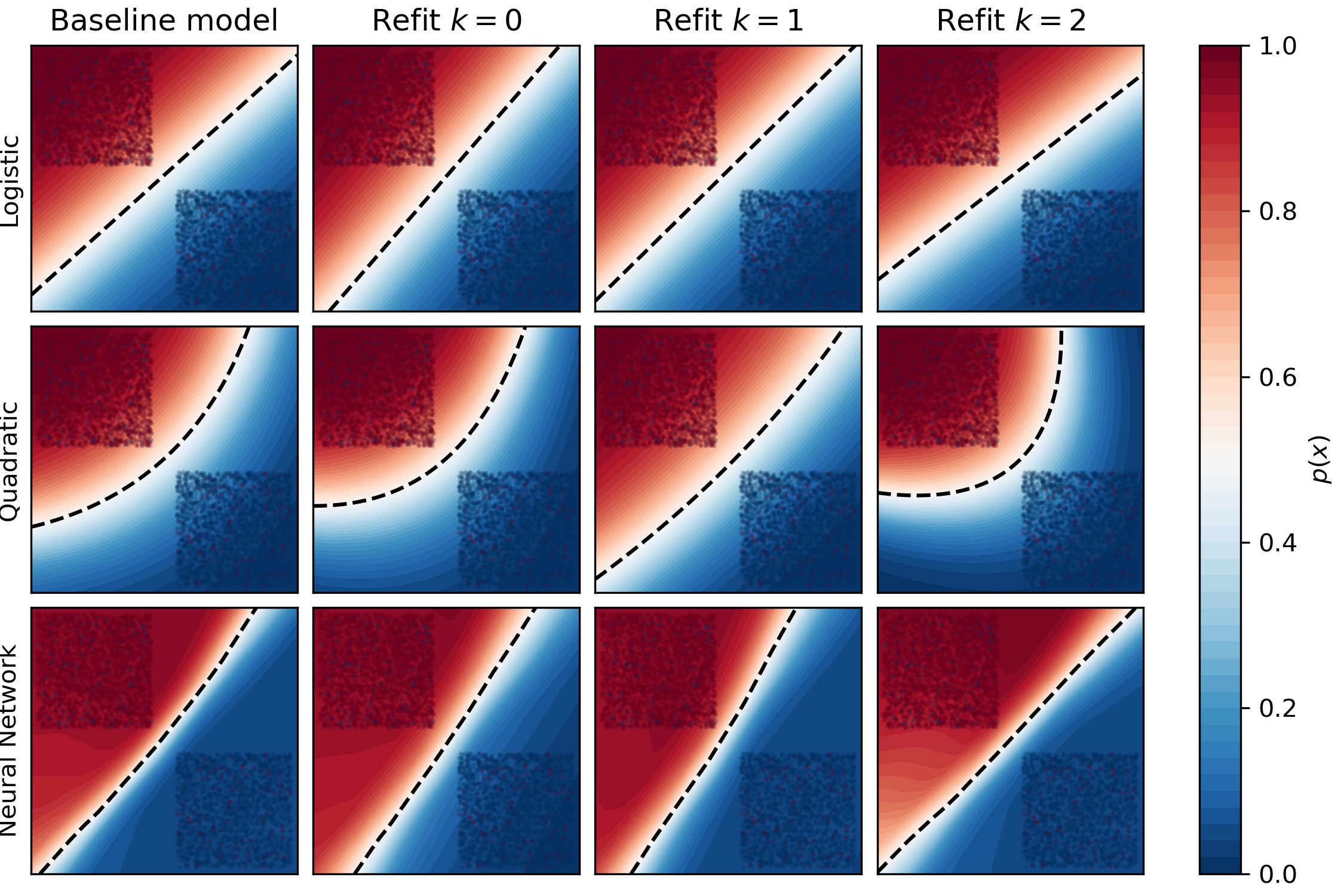}
            \caption{Probability landscapes of trained models}
            \label{fig:rashomon_gradients}
        \end{subfigure}
    \end{minipage}
    \caption{\textbf{Rashomon data}: Prediction (a), gradient explanation regret (b), and gradient similarity regret (c) curves, plotted across classification probabilities for Rashomon data; points are colored by their true probabilities. In (d), we plot the prediction landscapes for each baseline model and three of the refit models. The three refit models were chosen to highlight large differences in the model landscapes.}
\end{figure}

In the last two experiments on synthetic data, we have a lack of observability, wherein the true decision rule is not discernible from the data. Thus, many different models can achieve similar classification accuracy. Indeed, all three models achieve similar accuracies (around $0.730$ for the experiment with correlated features and around $0.948$ for the Rashomon experiment), and the variation in the underlying models is qualitatively discernible within both the rows and the columns of the probability landscapes plotted in Fig.~\ref{fig:corr_gradients} and Fig~\ref{fig:rashomon_gradients}.

While the prediction and explanation regret curves appear to align closely for the Rashomon experiment, we note that these curves only consider the training points, and all models find decision rules that almost perfectly predict these points. Indeed, the models are so confident in their classifications that no points get attributed $p=0.5$. Thus, the distinction between the two kinds of regret is better captured by looking at the variance in probability landscapes across re-trained models (in Fig. \ref{fig:rashomon_gradients}). We interestingly observe quite different trends in the explanation and prediction regret curves for the correlation experiment. While there is both high prediction regret and high variance in prediction regret around $p=0.5$, we observe relatively higher explanation regret around $p=0.25$ and $p=0.75$ for the logistic models. This again aligns with our bound in Theorem~\ref{thm:regret-bound} and the Remark~\ref{rem:maxima_of_regret} about the maxima of the explanation regret.

For the correlated (Figure~\ref{fig:corr_sim_regret}) and Rashomon data (Figure~\ref{fig:rashomon_sim_regret}), we also plot the similarity regret~\eqref{eq:similarity_regret}, which tells us the aggregate cosine similarity across features. For gradient-based explanations and the logistic model, the similarity regret is uninformative: The normalized explanation equals $\frac{\bm \theta}{\norm{\bm \theta}}$, which is constant across samples. The similarity regret, however, demonstrates significant variation for the quadratic and neural network models. In the correlation data or the quadratic models, individuals with extreme baseline model probabilities tend to have higher similarity regret, as opposed to the neural network, which has much less clear boundaries, and for which the largest angular regret occurs for individuals close to 0.50 baseline probability. This variability can be interpreted using the model landscapes: as mentioned, in Figure~\ref{fig:corr_gradients} and Figure~\ref{fig:rashomon_gradients}, we see that the variability in the model landscapes is quite significant across refit models, leading to large changes in angle across models for some individuals. Furthermore, this large variability is \textit{not} reflected by prediction regret, which remains consistently small for all datasets. This indicates that explanation regret metrics can effectively provide information about reliability beyond that which prediction regret can capture.
\subsection{Real-Data Experiments}\label{sec:real}
 We investigate aggregated regret and similarity regret in predictive models trained on the COMPAS dataset applying Algorithm~\ref{alg:obs_regret}.

\begin{figure}[!htbp]
    \centering
\includegraphics[width=\linewidth]{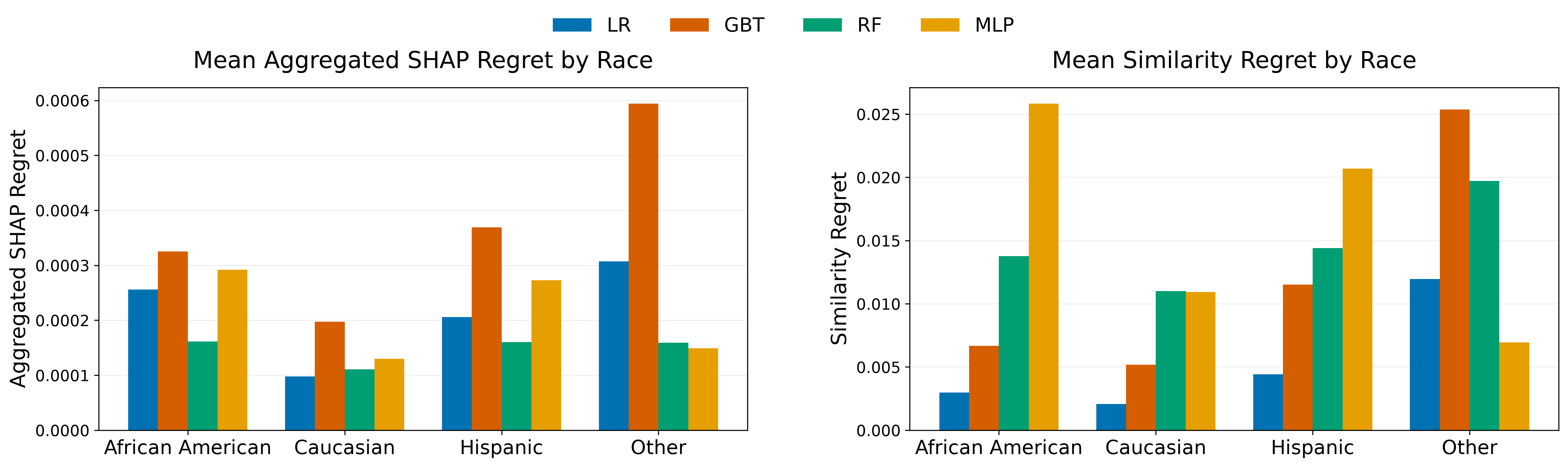}
    \caption{Mean aggregated SHAP regret (left) and similarity regret (right) across racial group for logistic regression (LR), gradient-boosted trees (GBT), random forests (RF), and multilayer perceptrons (MLP) on COMPAS dataset. }
    \label{fig:compas_shap}
\end{figure}

 In particular, we examine how explanation instability varies across model architectures and demographic groups, and whether explanation regret is associated to prediction regret. We adopt SHAP-based explanation regret for our real-data experiments, as the dataset contains discrete categorical features for which gradient-based explanation regret is less appropriate. 
\paragraph{Dataset.} We use the COMPAS dataset, previously studied by Marx et al.~\cite{marx2020predictive} for a criminal recidivism prediction, with race and sex as sensitive attributes. We adopt the one-hot encoded version provided by George et al.~\cite{george2025observational} and investigate differences in regret metrics across racial groups. The dataset contains 6,172 observations, with approximately 11.2\% belonging to the "violent" class. The COMPAS dataset has been shown to have limitations \cite{bao2021s} as a benchmark; accordingly, we use it only as a case study and do not aim to draw societal conclusions from this analysis. 
\paragraph{Experiment Setup.} We use an 80/20 stratified train-test split to preserve the original class distribution. We consider four classification models: logistic regression (LR), gradient-boosted trees (GBT), random forests (RF), and a multilayer perceptron (MLP). Following Algorithm~\ref{alg:obs_regret}, for each model, we generate $K=100$ resampled training datasets and compute the prediction regret, aggregated regret, and similarity regret with respect to SHAP~\eqref{eq:george_regret}.
\paragraph{Results.} Figure~\ref{fig:compas_shap} compares the mean aggregated SHAP regret and similarity regret across four racial groups---African American, Caucasian, Hispanic, and Other---for the four model architectures. We observe substantial variation in explanation regret across both models and demographic groups. In particular, GBT generally exhibits the highest aggregated SHAP regret, whereas RF consistently produces relatively low aggregated SHAP regret across all four racial groups. Caucasian observations generally exhibit the lowest aggregated SHAP regret, while the relative ordering of the remaining groups depends on the model choices. These findings suggest that explanation regret is not uniform across demographic groups and may depend on the underlying predictive model. Interestingly, the patterns differ when considering similarity regret. Although RF exhibits relatively low aggregated SHAP regret, its similarity regret is comparatively high, particularly relative to LR. Similarly, MLP exhibits high similarity regret for African American and Hispanic observations despite having lower aggregated SHAP regret than GBT in these groups. These differences suggest that variability in attribution magnitude and variability in attribution direction capture distinct aspects of explanation regret, highlighting the importance of considering multiple complementary regret measures.

\begin{figure}[!htbp]
    \centering
\includegraphics[width=1\linewidth]{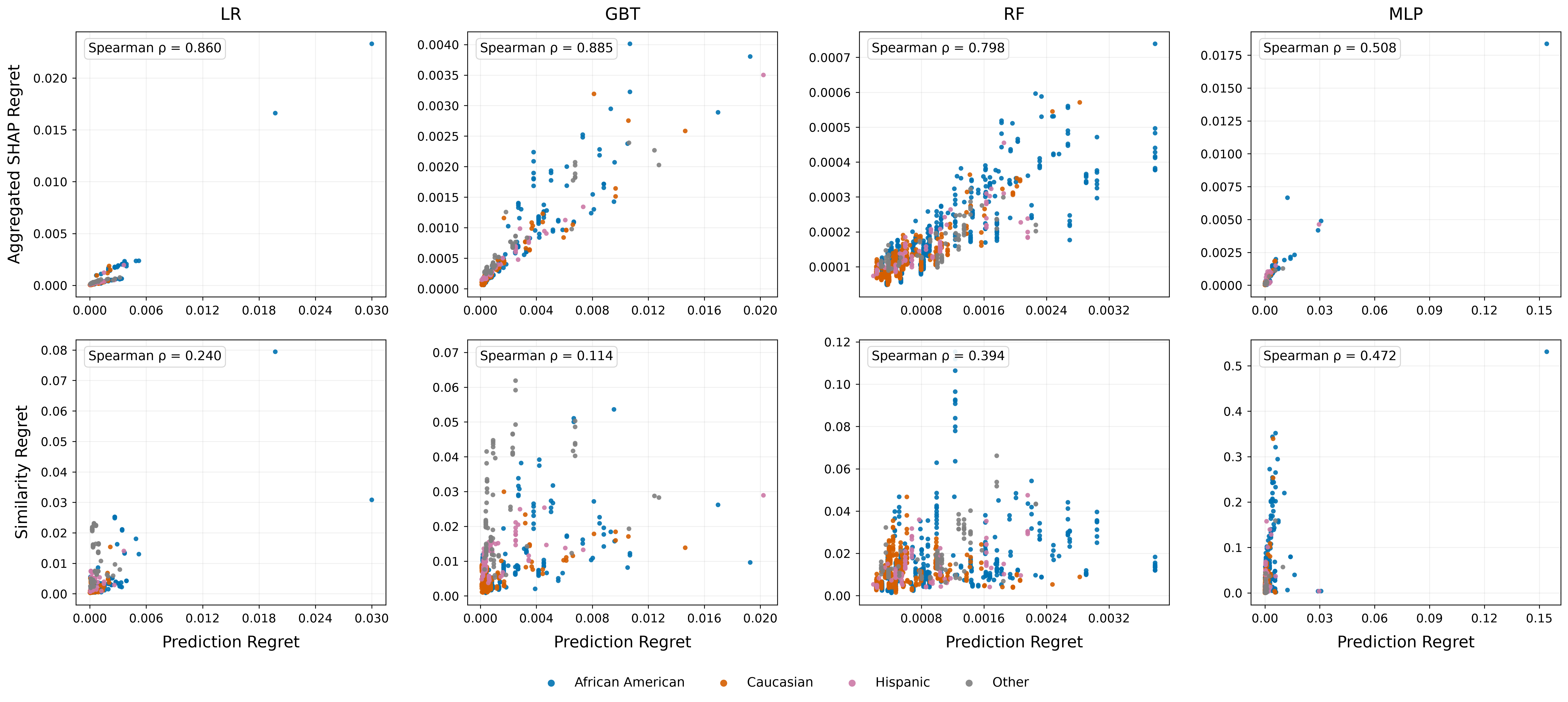}
    \caption{Relationships between prediction regret and SHAP-based explanation regret across four models: logistic regression (LR), gradient-boosted trees (GBT), random forests (RF), and multilayer perceptrons (MLP).}
    \label{fig:compas_shap2}
\end{figure}

Next, we investigate the relationship between explanation regret and prediction regret across different models. Figure~\ref{fig:compas_shap2} presents scatterplots of aggregated SHAP regret versus prediction regret (top row) and similarity regret versus prediction regret (bottom row) of all four models, with observations colored by racial group. We observe a strong positive correlation between aggregated SHAP regret and prediction regret across all models, with Spearman rank correlation range from $\rho = 0.508$ to $\rho=0.885$. These results indicate that observations with greater variability in predicted probabilities also tend to exhibit greater variability in SHAP feature attributions. In contrast, the relationship between similarity regret and prediction regret is substantially weaker, with Spearman correlations ranging from $\rho=0.114$ to $\rho=0.472$. This suggests that variability in the direction of SHAP explanations is less closely associated with prediction instability than variability in attribution magnitudes. 

Taken together, these results demonstrate that aggregated SHAP regret and similarity regret capture different aspects of explanation instability under observational multiplicity. While aggregated SHAP regret is strongly associated with prediction regret across all four models, similarity regret exhibits a weaker and less consistent relationship. Moreover, the observed levels of explanation instability vary across demographic groups, with patterns that depend on both the predictive model and the regret measure. These findings highlight the importance of evaluating observation multiplicity at both the prediction and explanation levels, as prediction regret alone does not fully characterize the variability observed in feature explanations.

\section{Limitations and directions for future work}

This work advances theory and empirical results towards quantifying the robustness of feature-level explanations across comparable models. However, we note several limitations, which indicate directions for future work.

First, the gradient-based feature importance is only applicable if the predictors are differentiable and hence continuous. However, real data is often categorical, which is why we used SHAP for the real-world experiments in Section 4.2. One can easily consider adaptations of gradient-based importance methods for discrete data, e.g., via finite difference approximations. More generally, since our explanation regret framework is agnostic to the choice of feature importance method, we encourage the use of additional measures for future work. Furthermore, we note that there are multiple approaches for summarizing explanation regret across all features with a global scalar, including simple aggregation and cosine similarity against the baseline model. For more expressive nonlinear models, we observed that the latter offered more distinct information than prediction regret and suggest that this would be an interesting avenue for exploration. 

We also note opportunities for theoretical development based on our work, in order to better understand explanation multiplicity. Our analysis in Section 3 elucidates the theory for explanation regret under linear models for both gradient-based and SHAP feature importance. It would be beneficial to additionally obtain tighter asymptotic analysis of the gradient-based explanation regret for logistic regression models given nonlinear features (we only derived a one-sided bound), and to do so for more sophisticated models (ex. MLPs and transformers). Similarly, while it is clear from our theoretical and empirical results that explanation regret characterizes additional information compared to previous prediction regret metrics, we believe that the community would benefit from the development of axioms for explanation multiplicity, in order to inform development and improve our ability to interpret the robustness of explanations offered by black box models.

\section*{Generative AI Usage Statement}

Claude Fable 5.1 and Opus 5.1 were used for initial brainstorming and literature search. An initial version of the experiments on synthetic data was produced with code assistance from Claude Opus 5.1. This code was then checked and completely rewritten by the authors for the official experiments in Section 4.1, and verified with Claude Fable 5.1. Figure 1 was produced using tikz code generated by Claude Opus 5.1 and Claude Fable 5.1.  ChatGPT 5.6-Luna and ChatGPT Plus were additionally used to assist with manuscript editing and literature review.

\section*{Ethical Considerations Statement}
This work was ethically motivated by the aim of increasing the transparency and interpretability of machine learning models, with the goal of developing tools for auditing models for alignment with equity and other social values. All experiments were conducted on synthetically generated data, with the exception of the publicly available COMPAS dataset, which is a standard recidivism dataset used in the explainable AI literature. We did not collect any additional data for the purpose of evaluation.

\section{Acknowledgment}
This work was initialized at the Women in Mathematics of Data Science Workshop in Vancouver, August 4th to 14th, organized by PIMS.

\bibliographystyle{abbrvnat}
\bibliography{bib_arxiv}

\appendix

\section{Calculations and Proofs}\label{app:proofs}
\subsection*{Logistic Regression and Gradient-based Feature Importance}
For logistic regression $f_{\bm \theta}(\vec x) = \sigma(\bm \theta^\top \vec x)$ with gradient-based
feature importance the sensitivity for a fixed individual $x_i$ and feature $j$ is according to~\eqref{eq:phi-grad} defined as
\begin{equation*}
    \phi_j^{\text{grad}}(\bm \theta) = \pi_i(\bm \theta)(1 - \pi_i(\bm \theta)) \theta_j ,\quad \text{ where } \pi_i(\bm \theta) = \frac{1}{1+\exp \left(-\vec x_i^\top \bm \theta\right)}.
\end{equation*}
The Fisher information is $\vec{H} = \sum_i p_i(1-p_i)\vec{x}_i\vec{x}_i^\top$.
To compute the gradient $\nabla_{\bm \theta} \phi_j^{\text{grad}}(\bm \theta)$, we apply the product rule, then
\begin{align}\label{eq:product_rule}
    \nabla_{\bm \theta} \phi_j^{\text{grad}}(\bm \theta) &= \theta_j \nabla_{\bm \theta} \left[(\pi_i(\bm \theta)(1 - \pi_i(\bm \theta))\right]  + \pi_i(\bm \theta)(1 - \pi_i(\bm \theta)) \nabla_w \theta_j\notag \\
    &=\theta_j \nabla_{\bm \theta} \left[\pi_i(\bm \theta)(1 - \pi_i(\bm \theta))\right]  + \pi_i(\bm \theta)(1 - \pi_i(\bm \theta)) \vec e_j
\end{align}
For the gradient of $\pi_i$, we calculate,
\begin{equation} \label{eq:grad_p}
    \nabla_{\bm \theta} \pi_i(\bm \theta) =  \pi_i(\bm \theta)(1 - \pi_i(\bm \theta)) \vec x_i.
\end{equation}
Next, we use the chain rule to get 
\begin{align}
    \nabla_{\bm \theta} \left[\pi_i(\bm \theta)(1 - \pi_i(\bm \theta))\right]  &= \nabla_{\bm \theta} [\pi_i(\bm \theta) - \pi_i(\bm \theta)^2] 
    = (1 - 2\pi_i(\bm \theta)) \nabla_{\bm \theta} \pi_i(\bm \theta) \nonumber \\
    &= (1 - 2\pi_i(\bm \theta)) \pi_i(\bm \theta)(1 - \pi_i(\bm \theta)) \vec x_i. \label{eq:grad_v}
\end{align}
Substituting \eqref{eq:grad_v} into \eqref{eq:product_rule}, we obtain the full gradient at the model weights $\bm \theta^*$, where $\pi_i(\bm \theta^*) = p_i$,
\begin{align} \label{eq:grad_f}
    \nabla_{\bm \theta} \phi_j^{\text{grad}}(\bm \theta^*) &= \theta_j^* \big[ (1 - 2p_i) p_i(1 - p_i) \vec x_i \big] + \big[ p_i(1 - p_i) \big] \vec e_j
    = p_i(1 - p_i) \big[ \theta_j^*(1 - 2p_i) x_i + e_j \big].
\end{align}

Finally, we substitute the gradient \eqref{eq:grad_f} back into the approximation \eqref{eq:regret-general}. Because $p_i(1 - p_i)$ is a scalar, its square can be factored out of the quadratic form,
\begin{align*}
    R_j^{\textup{obs}}(\vec x_i) &
    \approx \Big( p_i(1 - p_i) \big[ \theta_j^*(1 - 2p_i) x_i + e_j \big] \Big)^\top \vec H^{-1} \Big( p_i(1 - p_i) \big[ \theta_j^*(1 - 2p_i) \vec x_i + \vec e_j \big] \Big) \notag\\
    &= \big[ p_i(1 - p_i) \big]^2 \Big( \theta_j^*(1 - 2p_i) \vec x_i + \vec e_j \Big)^\top \vec H^{-1} \Big( \theta_j^*(1 - 2p_i) \vec  x_i + \vec e_j \Big).
\end{align*}

\subsection*{Proof of Theorem~\ref{thm:regret-bound}}
\begin{proof}
If $p_i\in\{0,1\}$, both sides vanish. Let $p_i\in(0,1)$ and $c \coloneqq  p_i(1-p_i) > 0$.

Remember that $\vec{H} = \sum_i p_i(1-p_i)\vec{x}_i\vec{x}_i^\top$. Every summand of $\vec H$ is positive semidefinite, hence
$\vec H \succeq c\,\vec x_i\vec x_i^\top$. Set $\vec y := \vec H^{-1}\vec x_i$ and
$s := \vec x_i^\top\vec H^{-1}\vec x_i = \vec x_i^\top\vec y \ge 0$. Then
\[
    s = \vec y^\top\vec H\vec y \ge c\,(\vec x_i^\top\vec y)^2 = c\,s^2 ,
\]
so $s \le 1/c$, i.e.\ $\vec x_i^\top\vec H^{-1}\vec x_i \le \big(p_i(1-p_i)\big)^{-1}$.\par

For $\vec a,\vec b\in\mathbb{R}^d$ and positive definite $\vec H^{-1}$, the inequality
$(\vec a-\vec b)^\top\vec H^{-1}(\vec a-\vec b)\ge 0$ gives
$(\vec a+\vec b)^\top\vec H^{-1}(\vec a+\vec b) \le 2\,\vec a^\top\vec H^{-1}\vec a + 2\,\vec b^\top\vec H^{-1}\vec b$.
With $\vec a = \theta^*_j(1-2p_i)\vec x_i$, $\vec b = \vec e_j$, 
\[
    \vec v_i^\top\vec H^{-1}\vec v_i
    \le 2(\theta^*_j)^2(1-2p_i)^2\,\vec x_i^\top\vec H^{-1}\vec x_i + 2(\vec H^{-1})_{jj}
    \le \frac{2(\theta^*_j)^2(1-2p_i)^2}{p_i(1-p_i)} + 2(\vec H^{-1})_{jj} .
\]
Multiplying by $[p_i(1-p_i)]^2$ proves the claim.
\end{proof}
\subsection*{The Rashomon Explanation Regret}
The set of models whose loss is within $\epsilon^2/2$ of the
optimum is locally approximated by the ellipsoid~\eqref{eq:rashomon_set}. 
Let $\phi_j(\vec x_i, f_{\bm \theta})$ be an explanation of feature $j$ for individual $i$ that is
differentiable in $\bm \theta$ at $\bm \theta^*$. Since $\vec x_i$ is fixed throughout, we abbreviate
$\phi_j(\bm \theta) \coloneqq \phi_j(\vec x_i, f_{\bm \theta})$.
Remember the definition of the Rashomon regret from~\eqref{eq:rashomon_regret},
\begin{equation*}
    R_j^{\textup{Rash},\phi}(\vec x_i)
    = \max_{\bm \theta \in \mathcal{S}_\epsilon} \phi_j(\bm \theta)
    - \min_{\bm \theta \in \mathcal{S}_\epsilon} \phi_j(\bm \theta).
\end{equation*}
Both extrema exist, since $\mathcal{S}_\epsilon$ is compact. A first-order Taylor expansion
around $\bm \theta^*$ gives, for $\bm \theta\in\mathcal{S}_\epsilon$ and $\Delta \coloneqq \bm \theta-\bm \theta^*$,
\begin{equation}\label{eq:linearized_phi}
    \phi_j(\bm \theta) \approx \phi_j(\bm \theta^*) + \nabla_{\bm \theta}\phi_j(\bm \theta^*)^\top \Delta .
\end{equation}
Substituting \eqref{eq:linearized_phi}, the constant term cancels and
\begin{equation*}
    R_j^{\textup{Rash},\phi}(\vec x_i) \approx
    \max_{\Delta^\top \vec H \Delta \le \epsilon^2} \nabla_{\bm \theta}\phi_j(\bm \theta^*)^\top \Delta
    - \min_{\Delta^\top \vec H \Delta \le \epsilon^2} \nabla_{\bm \theta}\phi_j(\bm \theta^*)^\top \Delta .
\end{equation*}
With the change of variables $\tilde\Delta := \vec H^{1/2}\Delta$, the constraint becomes the
Euclidean ball $\|\tilde\Delta\|_2 \le \epsilon$ and
$\nabla_{\bm \theta}\phi_j(\bm \theta^*)^\top\Delta
= \big(\vec H^{-1/2}\nabla_{\bm \theta}\phi_j(\bm \theta^*)\big)^\top\tilde\Delta$.
By the Cauchy-Schwarz inequality, 
\begin{equation*}
    \max_{\|\tilde\Delta\|_2\le\epsilon} \big(\vec H^{-1/2}\nabla_{\bm \theta}\phi_j(\bm \theta^*)\big)^\top\tilde\Delta
    = -\min_{\|\tilde\Delta\|_2\le\epsilon} \big(\vec H^{-1/2}\nabla_{\bm \theta}\phi_j(\bm \theta^*)\big)^\top\tilde\Delta
    = \epsilon\sqrt{\nabla_{\bm \theta}\phi_j(\bm \theta^*)^\top \vec H^{-1}\nabla_{\bm \theta}\phi_j(\bm \theta^*)} .
\end{equation*}
Here, equality holds if
$\tilde\Delta = \pm\epsilon\,\vec H^{-1/2}\nabla_{\bm \theta}\phi_j(\bm \theta^*)
/\|\vec H^{-1/2}\nabla_{\bm \theta}\phi_j(\bm \theta^*)\|_2$
(if $\nabla_{\bm \theta}\phi_j(\bm \theta^*)\neq 0$). Hence
\begin{equation}\label{eq:rashomon_closed_form}
    R_j^{\textup{Rash},\phi}(\vec x_i) \approx
    2\epsilon\sqrt{\nabla_{\bm \theta}\phi_j(\bm \theta^*)^\top \vec H^{-1}\nabla_{\bm \theta}\phi_j(\bm \theta^*)} .
\end{equation}
Note that the only approximation in \eqref{eq:rashomon_closed_form} is the linearization
\eqref{eq:linearized_phi}. The optimization over the ellipsoid is solved exactly. Then, due to the formula~\eqref{eq:regret-general},
$R_j^{\textup{obs},\phi}(\vec x_i) \approx \nabla_{\bm \theta}\phi_j(\bm \theta^*)^\top \vec H^{-1}\nabla_{\bm \theta}\phi_j(\bm \theta^*)$,
and
\begin{equation*}
    R_j^{\textup{Rash},\phi}(\vec x_i) \approx 2\epsilon \sqrt{ R_j^{\textup{obs},\phi}(\vec x_i) }.
\end{equation*}
which is~\eqref{eq:rash_obs_relation}.
\end{document}